\documentclass{article}
\usepackage{iclr2027_conference,times}
\usepackage[section]{placeins}
\usepackage{float}
\usepackage[T1]{fontenc}
\usepackage[utf8]{inputenc}
\usepackage{amsmath,amssymb,amsthm,bm}
\usepackage{graphicx,booktabs,tabularx,array}
\usepackage{xcolor}
\usepackage{hyperref}
\usepackage{url}
\usepackage{microtype}
\definecolor{linkblue}{HTML}{164F89}
\hypersetup{
  colorlinks=true,
  citecolor=linkblue,
  linkcolor=linkblue,
  urlcolor=linkblue,
  pdftitle={SPIN-BO: Source-Guided Protein–Protein Interaction Discovery for New Targets},
  pdfauthor={Chenyu Bi, Yun Wang, Xiaowen Xie, Molei Liu}
}

\newcommand{\method}{SPIN-BO}

\newsavebox{\spinTableBox}
\newcommand{\fitTable}[1]{%
  \sbox{\spinTableBox}{#1}%
  \ifdim\wd\spinTableBox>\linewidth
    \resizebox{\linewidth}{!}{\usebox{\spinTableBox}}%
  \else
    \usebox{\spinTableBox}%
  \fi
}

\AddToHook{env/table/begin}{%
  \setlength{\belowcaptionskip}{10pt}%
}

\title{SPIN-BO: Source-Guided Protein–Protein\\
Interaction Discovery for New Targets}
\author{%
  \large Chenyu Bi\textsuperscript{1}\qquad
  Yun Wang\textsuperscript{2}\qquad
  Xiaowen Xie\textsuperscript{3}\qquad
  Molei Liu\textsuperscript{2,4}\thanks{\textit{Corresponding author}\enspace
  \href{mailto:moleiliu@bjmu.edu.cn}{moleiliu@bjmu.edu.cn}}\\[5pt]
  \normalfont\small\textsuperscript{1}\,Department of Biostatistics, Epidemiology and Informatics,\\
  \normalfont\small\hspace*{0.61em}Perelman School of Medicine, University of Pennsylvania, Philadelphia, PA, USA\\[1pt]
  \normalfont\small\textsuperscript{2}\,Department of Biostatistics, Peking University Health Science Center, Beijing, China\\[1pt]
  \normalfont\small\textsuperscript{3}\,School of Pharmaceutical Sciences, Peking University, Beijing, China\\[1pt]
  \normalfont\small\textsuperscript{4}\,Beijing International Center for Mathematical Research, Peking University, Beijing, China%
}
\iclrfinalcopy

\begin{document}
\begingroup
  \setlength{\tabcolsep}{0pt}
  \setcounter{footnote}{1}
  \maketitle
\endgroup
\fancyhead{}
\renewcommand{\headrulewidth}{0pt}

\begin{abstract}
Protein engineering often requires optimizing a common mutational library against multiple interaction partners, but experimentally mapping a complete interaction landscape for every new partner is costly. Existing landscapes from related partners offer valuable prior knowledge, yet transferring this knowledge is challenging because shared mutational trends coexist with partner-specific effects. We introduce SPIN-BO, a source-guided Bayesian optimization framework for discovering high-response variants against a new interaction partner under a limited target-assay budget. SPIN-BO reuses previous interaction landscapes through two complementary transfer mechanisms. First, an adaptively calibrated source-response mean uses sparse target assays to learn how the source profiles should be weighted and combined for the new partner. Second, a source-supervised protein-pair representation, learned from pretrained protein language model embeddings, defines the geometry of a target-specific Gaussian-process residual, enabling sparse target measurements to generalize across the mutant library while capturing target-specific structure not explained by transferred source patterns. As target assays accumulate, SPIN-BO continually recalibrates how source landscapes contribute to prediction, updates predictive uncertainty, and selects the next variants to test. Controlled semi-synthetic experiments show that response-level and representation-level transfer provide complementary benefits across different source--target relationships. Across 54 retrospective discovery tasks from the human bZIP interaction network, SPIN-BO achieves a mean optimum-success rate of 95.0\% at 200 target assays, compared with 73.3\% for target-only Bayesian optimization, and outperforms all three adapted source-aware transfer-BO baselines across all four discovery metrics.
\end{abstract}

\section{Introduction}
\label{sec:introduction}

Protein--protein interactions (PPIs) connect molecular recognition to cellular function, and many protein-engineering campaigns seek to reprogram one side of an interaction while holding the other partner fixed. In a common experimental setting, a partner protein is challenged with a library of variants of the interacting protein, with the goal of identifying mutations that improve affinity, specificity, or another interaction-related phenotype. Such campaigns can produce substantial functional gains: for example, engineering the natural protease inhibitor N-TIMP2 against MMP-14 yielded variants with nearly 900-fold stronger affinity and up to 16,000-fold greater specificity over related metalloproteinases \citep{sim_arkadash2017}. Yet mutational effects are inherently partner dependent. Related partners may share broad mutational preferences, while individual substitutions can have markedly different effects across interaction contexts. Quantitative N-TIMP2 interaction landscapes against homologous MMPs illustrate this combination of shared mutational patterns and partner-specific effects \citep{sim_aharon2020}. Such interaction maps are highly informative, but comprehensive screening across mutant--partner pairs is experimentally intensive. This raises a natural transfer question: when historical interaction measurements from one or more related partners are available, can they be reused to accelerate discovery for a new partner without assuming that the new partner follows the same mutational landscape?

We study this as a \emph{cross-partner discovery} problem, in which historical measurements from source partners inform a common mutant library, while only a small number of sequential assays can be collected for a new target partner. Addressing this problem requires a search strategy that can exploit reusable source knowledge while continually adapting its relevance to the new partner as target measurements accumulate. Bayesian optimization (BO) provides an efficient framework for such expensive experimental search by using a probabilistic surrogate to decide which variants to measure next \citep{frazier2018}. In protein engineering, pretrained protein language models (PLMs) provide informative representations of sequence variation \citep{alley2019}, while recent active learning systems have demonstrated the value of iterative model-guided experimentation \citep{yang2025}. These advances, however, do not directly address how information from related interaction landscapes should be incorporated when optimizing a new target. Standard target-specific optimization largely treats each new partner as a separate search problem, leaving available source interaction landscapes unused. At the other extreme, directly transferring source-response patterns can be unreliable because broad mutational trends may be shared while individual variant effects remain partner specific. This creates two complementary challenges: determining how source-response patterns should inform prediction for the new partner, and learning the remaining target-specific structure from only a limited number of target measurements.

To address these two challenges, we introduce \textbf{SPIN-BO} (\textbf{S}ource-Guided \textbf{P}rotein--Protein \textbf{I}nteraction Discovery for \textbf{N}ew Targets), a source-guided Bayesian optimization framework that transfers information from existing interaction landscapes at both the response and representation levels. At the response level, an adaptively calibrated source-response mean uses sparse target assays to learn how the source profiles should be weighted and combined for the new partner. At the representation level, a source-supervised protein-pair representation, learned from pretrained PLM embeddings, defines the geometry of a target-specific Gaussian-process residual, enabling sparse target measurements to generalize across the mutant library while capturing target-specific structure not explained by transferred source patterns. As new target assays are collected, SPIN-BO continually recalibrates its use of source information, updates predictive uncertainty, and uses the resulting surrogate to guide the next batch of experiments.

Our main contributions are:
\begin{itemize}
    \item We formulate assay-efficient optimization for a new interaction partner as a \emph{cross-partner discovery} problem, where historical interaction measurements from several source partners are available over a common mutant library, while only a limited number of target assays can be acquired sequentially for the new partner.

    \item We introduce SPIN-BO, a source-guided Bayesian optimization framework that transfers cross-partner information at both the response and representation levels. As target assays accumulate, SPIN-BO adaptively re-estimates the source-response weights to learn which source landscapes remain relevant and how they should be combined, while source supervision provides an interaction-aware representation for target-specific residual modeling.

    \item We demonstrate that previously measured interaction landscapes can accelerate discovery for new partners and characterize when different forms of transfer are beneficial. Controlled semi-synthetic experiments reveal complementary roles of response-level and representation-level transfer, while retrospective evaluation on the human bZIP interaction network shows consistent improvements over target-only optimization.

\end{itemize}

\section{Related Work}
\label{sec:related_work}

\paragraph{Protein engineering and cross-partner discovery.}

Protein engineering increasingly uses iterative, model-guided experimental design under limited assay budgets. Machine-learning-guided directed evolution learns sequence--function relationships from measured variants \citep{yang2019mlde}, while systems such as ALDE \citep{yang2025} and EVOLVEpro \citep{jiang2025} combine iterative selection with uncertainty-aware models or pretrained PLM representations. BioBO further incorporates multimodal biological representations and enrichment-derived priors into perturbation design \citep{li2026biobo}. These approaches improve sample-efficient optimization but largely treat each target landscape as a separate discovery problem. A complementary line of work transfers information across previously measured protein landscapes to predict variant effects or reconstruct fitness landscapes for new proteins \citep{gray2018,jagota2023,chen2023}. We instead study a cross-partner discovery problem, where historical source-partner measurements are available for a shared mutant library and the goal is to identify high-response variants for a new target using only a small number of sequential assays. This objective differs fundamentally from landscape reconstruction: accurate recovery of an entire landscape is neither required nor necessarily sufficient for rapid discovery of its best variants.

\paragraph{Transfer Bayesian optimization across related tasks.}

Transfer BO reuses historical tasks in several ways. Multi-task BO models source and target functions through learned cross-task covariance \citep{swersky2013}, while representation-based approaches learn features shared across optimization problems \citep{perrone2018}; both transfer through learned task or feature structure rather than using aligned source-response profiles as explicit target predictors. RGPE adaptively weights fixed source surrogates according to agreement with target observations \citep{feurer2022}, whereas BOLT transfers previous optimization experience primarily through initialization \citep{zeng2026}. Our cross-partner setting provides candidate-aligned source-response information: observed source measurements can be complemented by source-only predictions for unmeasured candidates, and SPIN-BO continually recalibrates their contribution as target assays accumulate. This differs from relying exclusively on transfer through task covariance, learned representations, source surrogates, or initialization.

\paragraph{Adaptive source transfer and target-specific discrepancy.}

The response-level component of SPIN-BO is related to a broader statistical lineage of calibration and discrepancy modeling, which combines an auxiliary response with a residual process \citep{kennedy2001}. More directly, DeltaBO models a target as a source function plus a source--target difference process \citep{lin2026deltabo}; the source contribution is fixed during target optimization, while new target observations update the discrepancy process. SPIN-BO instead makes the transferred response itself target-adaptive: it learns a target-specific combination of the measured source landscapes and repeatedly re-estimates their contributions as target assays accumulate, while a target-specific GP residual captures remaining structure. This adaptivity also differs from DynMeanBO, which places external expert knowledge in the GP mean and progressively attenuates its influence according to a prescribed decay schedule \citep{qu2026}; SPIN-BO instead uses target observations to learn which source patterns remain relevant and how they should be combined.

\section{Proposed Method}
\label{sec:method}

\subsection{Problem Definition}
\label{sec:problem}

Let $\mathcal{B}=\{B_m\}_{m=1}^M$ denote a common library of $M$ protein mutants, $A_1^{\mathcal S},\ldots,A_S^{\mathcal S}$ a set of source partners, and $A^{\mathcal T}$ a new target partner. For each source partner $A_s^{\mathcal S}$, historical responses $Y_{sm}^{\mathcal S}$ are observed for a subset of mutants $\mathcal O_s\subseteq\{1,\ldots,M\}$, with $S\geq1$ and potentially different subsets across sources. Before target optimization, missing source entries can be predicted separately for each source using its observed data, yielding completed covariates $\widetilde{Y}_{sm}^{\mathcal S}$ throughout the candidate library; observed entries remain unchanged. Full source coverage is the special case $\mathcal O_s=\{1,\ldots,M\}$. Details and a retrospective assessment appear in Appendix~\ref{app:sparse-source}. We assume that no target responses are observed before the campaign begins. The campaign first collects an initial set of target measurements, after which additional measurements are acquired adaptively in batches.

For mutant $B_m$, let $f_m=f(A^{\mathcal T},B_m)$ denote its latent interaction response with the target partner. We orient the response so that larger values correspond to more desirable interactions. Querying $B_m$ reveals
\[
Y_m^{\mathcal T}=f_m+\varepsilon_m,
\qquad
\varepsilon_m\sim\mathcal{N}(0,\sigma_\varepsilon^2),
\]
with independent observation noise. At any stage of the campaign, let $O\subseteq\{1,\ldots,M\}$ denote the indices of mutants already measured against the target and $U=\{1,\ldots,M\}\setminus O$ the remaining candidate pool. Mutants are selected from $U$ in batches, and their responses are observed only after all mutants in the batch have been assayed.

The global optimum is the highest-response mutant in the library,
\[
m^\star
=
\arg\max_{m\in\{1,\ldots,M\}}
f(A^{\mathcal T},B_m)
=
\arg\max_{m\in\{1,\ldots,M\}} f_m.
\]
Our objective is \emph{budgeted discovery}: given a total target-assay budget $B_{\mathrm{tot}}$, identify $m^\star$ and other high-response variants using only a limited number of target measurements. Throughout, historical source observations are treated as pre-existing information; they do not count toward the target-assay budget.

\subsection{Method Overview}
\label{sec:method_overview}

\method{} leverages existing interaction landscapes through two complementary transfer mechanisms, corresponding to the two forms of information available from the source partners. At the \emph{response level}, completed source response profiles provide candidate-specific information about how each mutant behaves across previously measured partners. Sparse target assays are used to adaptively calibrate how these profiles should be weighted and combined for the new partner. At the \emph{representation level}, source partner--mutant interactions supervise a protein-pair representation built from PLM embeddings. This learned representation defines the geometry of a target-specific GP residual, allowing sparse target measurements to generalize across the mutant library.

\begin{figure}[t]
    \centering
    \includegraphics[width=\linewidth]{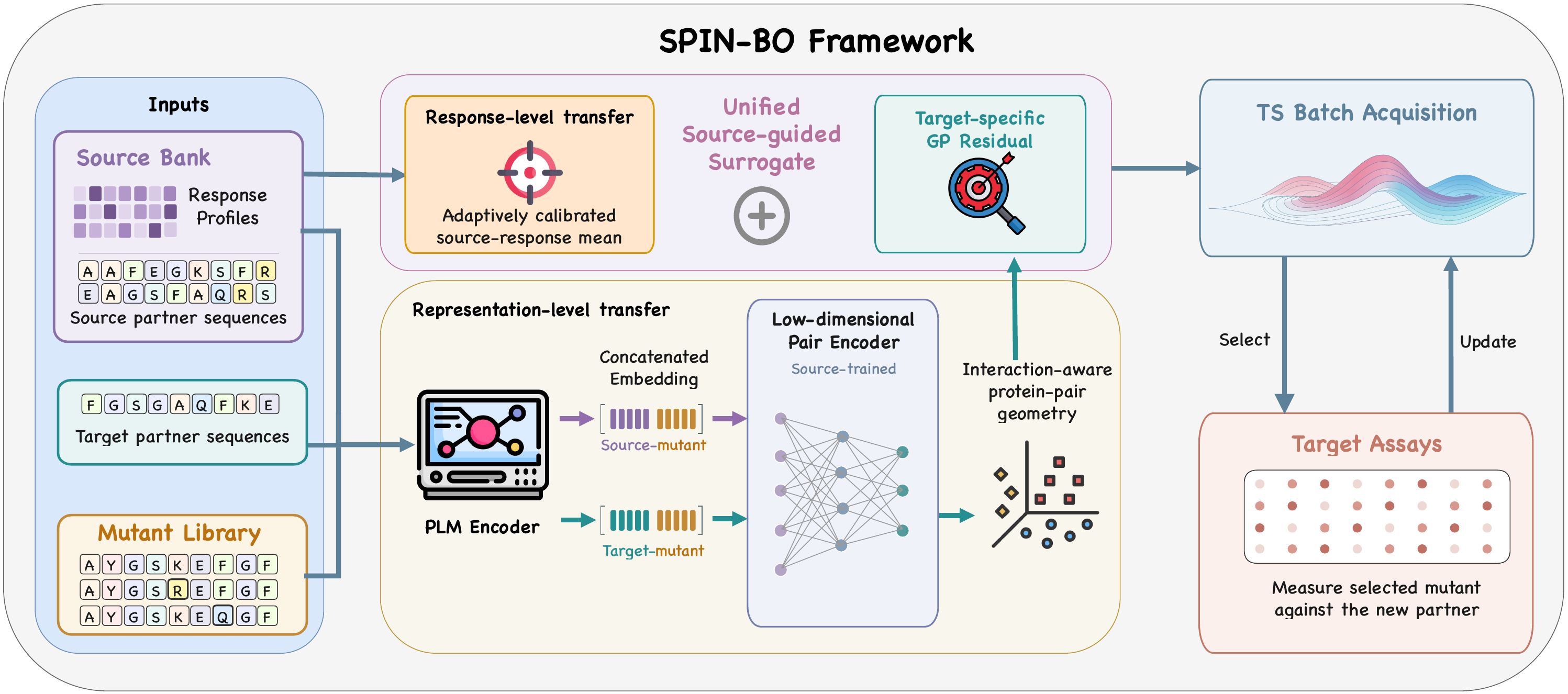}
    \caption{\textbf{Overview of \method{} for source-guided PPI discovery.}
    Source interaction landscapes are reused through two complementary transfer mechanisms: response-level transfer via an adaptively calibrated source-response mean, and representation-level transfer via a source-supervised protein-pair geometry. These components are combined in a unified source-guided surrogate with a target-specific GP residual. The surrogate drives batch Thompson-sampling acquisition, and newly observed target assays are used to update the model for the next round.}
    \label{fig:overview}
\end{figure}

The two transfer mechanisms are combined in a unified source-guided target surrogate: the calibrated source-response mean captures transferable response patterns, while the target-specific GP residual captures structure not explained by those transferred patterns. As new target assays are collected, the surrogate is recalibrated and its predictive uncertainty is updated. The resulting joint predictive distribution is then used to select the next batch of mutants to assay. Figure~\ref{fig:overview} summarizes the overall procedure.

\subsection{Response-Level Transfer}
\label{sec:response_transfer}
The first transfer mechanism uses the source interaction profiles, completed when necessary before target optimization. For each mutant $B_m$, let $s_m=(\widetilde{Y}^{\mathcal S}_{1m},\ldots,\widetilde{Y}^{\mathcal S}_{Sm})^\top$ denote its completed responses across the $S$ source partners, and define $h_m=(1,s_m^\top)^\top$. We represent the transferred response-level information through an adaptively calibrated mean
\[
a_{\mathcal S}(B_m;\beta)
=
h_m^\top\beta
=
\beta_0+\sum_{s=1}^S \beta_s \widetilde{Y}^{\mathcal S}_{sm}.
\]
Instead of directly carrying a source landscape over to the new partner, the coefficients $\beta$ are learned from the target assays collected so far and are recalibrated as new target measurements accumulate. This adaptivity allows the model to continuously adjust the relevance of each source profile to the new target. With multiple source partners, the model learns how their response profiles should be weighted and combined for the new interaction partner.

This mechanism transfers information at the response level: the influence of each source profile on target prediction adapts to its agreement with the target assays observed so far, allowing source contributions to evolve as the campaign progresses rather than remain fixed. The calibration is performed jointly with the target-specific residual model introduced below. Additional details on the source-response design and initialization are provided in Appendix~\ref{app:response_details}.

\subsection{Representation-Level Transfer}
\label{sec:representation_transfer}

The second transfer mechanism uses source interaction data to learn how partner--mutant pairs should be represented. Each protein is first embedded using the pretrained ESM2-650M model \citep{lin2023esm}, and the partner and mutant embeddings are concatenated to form the pair representation $r(A,B)=[e(A);e(B)]$. A low-dimensional encoder $g_\theta$ is then trained on source partner--mutant pairs using their measured interaction responses as supervision, excluding imputed labels from encoder training, refining the pretrained PLM space toward interaction-relevant variation observed in the source data. Before target optimization begins, the encoder is frozen and applied to each target--mutant pair to obtain $z_m=g_{\widehat{\theta}}(r(A^{\mathcal T},B_m))$.

These representations define the geometry used by the target-specific residual model. Target measurements for one mutant can therefore inform predictions for other mutants that are nearby in the learned protein-pair space. The residual GP itself remains target specific: source interaction data determine the geometry through the frozen encoder, whereas the residual response structure is learned from target assays collected during the campaign. Architecture, training, and preprocessing details are provided in Appendix~\ref{app:representation_details}.

Importantly, the transferred components play different roles during target optimization. The source-supervised protein-pair encoder is learned once from the source interactions and then frozen, providing a stable interaction-aware geometry, whereas the source-response calibration and target-specific residual process are repeatedly updated as target assays accumulate. This separation preserves reusable source structure while allowing source--target relevance and target-specific variation to adapt to the new partner.

\subsection{Unified Source-Guided Target Surrogate}
\label{sec:surrogate}

The two transfer mechanisms are combined in a single target surrogate. For mutant $B_m$, we model the latent target response as
\begin{equation}
f_m
=
\underbrace{a_{\mathcal S}(B_m;\beta)}_{\text{response-level transfer}}
+
\underbrace{\delta(z_m)}_{\text{target-specific residual}},
\qquad
\delta\sim\mathcal{GP}(0,K_\eta).
\label{eq:surrogate_model}
\end{equation}
The first term is the adaptively calibrated source-response mean. It directly transfers candidate-level response information from the completed source profiles and learns from the observed target assays how those source profiles should be combined for the new partner. The second term is a target-specific GP residual that captures response structure not explained by the transferred source patterns. Its covariance is defined in the source-supervised protein-pair representation introduced above, so that nearby target--mutant pairs can share information through the residual GP. We use an isotropic Mat\'ern-$5/2$ kernel in the learned representation space.

Suppose that $n=|O|$ target mutants have been observed. Let $H$ collect their source-response features, $y\in\mathbb{R}^n$ their observed target responses, and $C_\eta$ denote the covariance matrix of the observed target responses induced by the residual GP and observation noise. For fixed covariance parameters $\eta$, the source-response mean is calibrated by generalized least squares,
\begin{equation}
\widehat{\beta}(\eta)
=
\left(
H^\top C_\eta^{-1}H
\right)^{-1}
H^\top C_\eta^{-1}y.
\label{eq:method_gls}
\end{equation}
The covariance parameters are estimated by restricted maximum likelihood (REML) \citep{patterson1971reml}, with $\widehat{\beta}$ recomputed as the covariance parameters change.

Conditioning on the observed target assays yields a joint posterior $f_U\mid y\sim\mathcal{N}(\mu_U,\Sigma_U)$ over the unmeasured candidate pool. The posterior mean $\mu_U$ combines the adaptively calibrated source-response mean with a correction learned from target residuals, while the posterior covariance $\Sigma_U$ captures uncertainty in both the target-specific residual process and the calibration of the source-response mean from limited target data. Thus, uncertainty in response-level transfer is propagated into prediction rather than treating the calibrated source contribution as fixed. For incomplete source landscapes, target-stage inference is conditional on the completed source profiles and frozen encoder. The explicit form of $C_\eta$, the kernel specification, the posterior mean and covariance, and the REML derivation are provided in Appendix~\ref{app:reml_details}.

The unregularized calibration requires a full-column-rank initial design with $n_0>S+1$ (Appendix~\ref{app:response_details}). For larger source banks, Appendix~\ref{app:many_source_regularization} derives a ridge-regularized extension that removes this algebraic constraint while retaining uncertainty-aware prediction; all experiments reported here use the unregularized formulation.

\paragraph{Batch acquisition.}
The resulting joint posterior is used to select the next batch of mutants through fantasy-conditioned Thompson sampling \citep{russo2016information,desautels2014parallel}. Within each batch, a Thompson sample is drawn over the remaining candidates and its maximizer is selected. The selected mutant is then assigned its current posterior mean as a fantasy observation before drawing a fresh Thompson sample for the next batch position. Once the batch has been assayed, the observed target responses are added to the data and the source-response calibration and target-specific residual model are refitted. Full acquisition and conditioning details are provided in Appendix~\ref{app:fantasy_details}.

\section{Controlled Simulations}
\label{sec:simulation}
We use semi-synthetic interaction landscapes to isolate the two transfer mechanisms in \method{}: response-level transfer through an adaptively calibrated source-response mean, and representation-level transfer through a PLM-informed, source-supervised protein-pair representation for target-specific residual modeling. By independently varying source--target response association and smooth response structure aligned with shared ESM-derived coordinates, we examine when each form of transfer is useful and when combining them improves discovery.

\paragraph{Controlled landscapes.}
Motivated by N-TIMP2--MMP specificity studies \citep{sim_arkadash2017,sim_aharon2020}, we construct a candidate library containing wild-type human N-TIMP2 and all single and double substitutions at seven interface sites, giving $M=7{,}715$ variants. MMP-10 serves as the target partner, and eight other human MMPs form the source panel. Protein sequences and ESM2 embeddings \citep{lin2023esm} are real, while the interaction responses are synthetic dimensionless scores designed to independently control source--target response association and smooth response structure.

Specifically, let $g_0,\ldots,g_8$ denote smooth functions of three shared ESM principal-component coordinates, and let $v_0,\ldots,v_8$ denote unstructured candidate-level variation. After centering and orthogonalization, we define
\begin{equation}
u_j
=
\sqrt{\gamma}\,g_j
+
\sqrt{1-\gamma}\,v_j,
\qquad
f_T=u_0,
\qquad
f_s
=
\rho_su_0+\sqrt{1-\rho_s^2}\,u_s.
\label{eq:sim_generator}
\end{equation}

The generator separates the two sources of transfer benefit targeted by \method{}. The parameter $\rho_s=\operatorname{Corr}_M(f_s,f_T)$ controls how directly source $s$ predicts the target response and therefore the information available for response-level transfer through the source-response mean. In contrast, $\gamma$ controls the fraction of response variation that is smooth in the shared ESM-derived coordinate system, determining how much structure source supervision can reveal for representation-level transfer. We cross $\rho\in\{0,0.3,0.6,0.9\}$ with $\gamma\in\{0,0.3,0.7,0.9,1\}$, assigning two sources $\rho_s=\rho$ and the remaining six $\rho_s=0$. This design creates regimes in which useful transfer arises primarily at the response level, at the representation level, through both mechanisms, or through neither. Additional construction details are provided in Appendix~\ref{app:sim_generator}.

\paragraph{Protocol, ablations, and evaluation.}
Each noiseless campaign begins with 24 target assays and acquires 24 additional batches of 16, for a total target budget of 408 assays. We evaluate five independently generated landscapes, with two optimization runs per landscape using different initialization and acquisition seeds; initial target observations are shared across methods.

Four GP variants isolate response-level and representation-level transfer. \textbf{\method{} (Both)} uses both the adaptive source-response mean and the source-supervised encoder. \textbf{SPIN-BO (Response Transfer)} retains response-level transfer but removes the learned encoder, using raw pretrained ESM geometry for the residual GP. \textbf{SPIN-BO (Representation Transfer)} retains representation-level transfer through \method{} (Both)'s frozen encoder but replaces the source-response mean with an intercept-only mean. \textbf{Target-only BO} removes both transfer mechanisms, using an intercept-only mean and raw ESM geometry without source responses. All four retain the same target-specific residual GP structure and share the fitting and acquisition procedures in Section~\ref{sec:method}. As external target-only comparators, we additionally include ALDE-style \citep{yang2025}, EVOLVEpro-style \citep{jiang2025}, and random search, which samples unmeasured candidates uniformly without replacement. We further compare with three general-purpose transfer-BO frameworks adapted to our cross-partner setting: DeltaBO \citep{lin2026deltabo}, which models source--target discrepancies; DynMeanBO \citep{qu2026}, which progressively attenuates a prior mean; and RGPE \citep{feurer2022}, which combines source surrogates through ranking-based weights. While these methods provide general mechanisms for knowledge transfer, \method{} is tailored to PPI discovery by jointly exploiting adaptively calibrated source-response profiles and source-supervised, PLM-derived interaction representations. All methods are evaluated under matched source information and target-assay budgets.

We evaluate both discovery speed and recovery of high-response variants. Integrated normalized regret (INR) summarizes the normalized regret trajectory over budgets 24--408, with lower values indicating faster discovery. Optimum success is the proportion of runs that have assayed a global optimum by a given budget, and Recall@20 is the fraction of the true top 20 target variants that have been assayed by that budget. Results are summarized across the five landscapes using the mean and standard error. Formal definitions of the evaluation metrics are provided in Appendix~\ref{app:sim_metrics}.

\begin{table}[t]
    \centering\small
    \renewcommand{\arraystretch}{0.90}
    \setlength{\tabcolsep}{2pt}
    \caption{\textbf{Complementary transfer mechanisms and transfer-BO comparisons at $(\rho,\gamma)=(0.6,0.9)$.}
    Mean (standard error) across five landscapes. OptSuccess $(408)$ denotes optimum success evaluated after 408 target assays, and $R_{20}(n)$ denotes Recall@20 at target budget $n$. Bold marks the best mean.}
    \label{tab:sim_focal}
    \resizebox{\linewidth}{!}{%
    \begin{tabular}{lcccc}
        \toprule
        Method & INR $\downarrow$ & \shortstack{OptSuccess $(408)$ $\uparrow$} & $R_{20}(200)$ $\uparrow$ & $R_{20}(408)$ $\uparrow$\\
        \midrule
        \method{} (Both) & $\mathbf{0.0096}\;(0.0018)$ & $\mathbf{1.000}\;(0.000)$ & $\mathbf{0.810}\;(0.066)$ & $\mathbf{0.935}\;(0.030)$ \\
        \shortstack[l]{SPIN-BO (Response Transfer)} & $0.0138\;(0.0011)$ & $0.700\;(0.200)$ & $0.655\;(0.106)$ & $0.880\;(0.084)$ \\
        \shortstack[l]{SPIN-BO (Representation Transfer)} & $0.0347\;(0.0052)$ & $0.600\;(0.245)$ & $0.350\;(0.093)$ & $0.550\;(0.084)$ \\
        DeltaBO-MS-TS & $0.0549\;(0.0123)$ & $0.400\;(0.187)$ & $0.140\;(0.026)$ & $0.295\;(0.055)$ \\
        DynMeanBO-MS-TS & $0.0712\;(0.0096)$ & $0.100\;(0.100)$ & $0.060\;(0.019)$ & $0.145\;(0.024)$ \\
        RGPE-2022-MS-TS & $0.0429\;(0.0098)$ & $0.300\;(0.200)$ & $0.200\;(0.087)$ & $0.280\;(0.103)$ \\
        Target-only BO & $0.0831\;(0.0134)$ & $0.000\;(0.000)$ & $0.035\;(0.010)$ & $0.105\;(0.012)$ \\
        ALDE-style & $0.0870\;(0.0171)$ & $0.200\;(0.200)$ & $0.055\;(0.022)$ & $0.155\;(0.060)$ \\
        EVOLVEpro-style & $0.0630\;(0.0126)$ & $0.200\;(0.122)$ & $0.120\;(0.029)$ & $0.240\;(0.057)$ \\
        Random & $0.1018\;(0.0167)$ & $0.000\;(0.000)$ & $0.025\;(0.016)$ & $0.045\;(0.020)$ \\
        \bottomrule
    \end{tabular}
    }%
\end{table}

\paragraph{Combining both transfer mechanisms improves discovery.}
We use $(\rho,\gamma)=(0.6,0.9)$ as a focal setting where both source--target response association and smooth ESM-aligned structure are informative. \method{} (Both) achieves an INR of $0.0096$, compared with $0.0138$ for SPIN-BO (Response Transfer), $0.0347$ for SPIN-BO (Representation Transfer), and $0.0831$ for Target-only BO (Table~\ref{tab:sim_focal}). It also reaches an optimum-success rate of $1.00$ by 408 assays, versus $0.70$, $0.60$, and $0.00$, respectively. The advantage is already clear at 200 assays, where \method{} (Both) recovers $81.0\%$ of the true top-20 variants compared with $65.5\%$ for SPIN-BO (Response Transfer); at 408 assays, the corresponding recalls are $93.5\%$ and $88.0\%$. Response-level transfer guides candidate prioritization through the calibrated source-response mean, while representation-level transfer provides geometry for target-specific residual modeling, yielding complementary gains when both signals are informative.

\begin{figure}[t]
    \centering
    \includegraphics[width=0.8\linewidth]{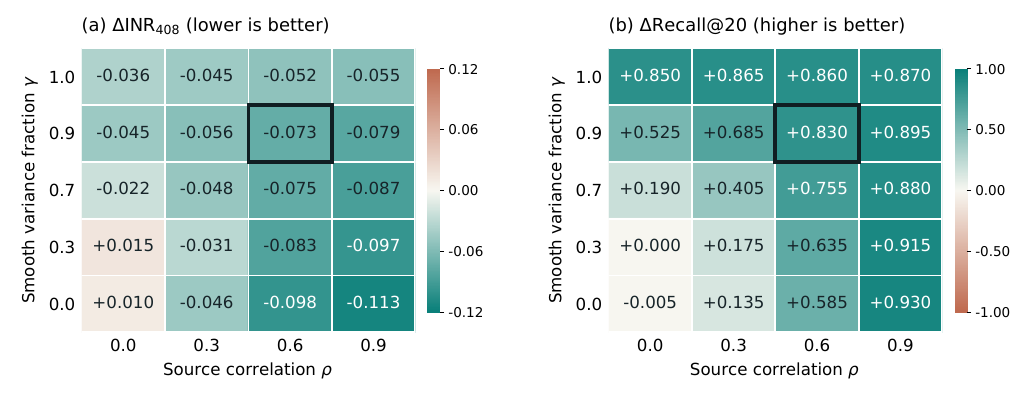}
    \caption{\textbf{Transfer gains depend on source--target association and smooth response structure.}
    Mean differences (\method{} (Both) minus Target-only BO) across five landscapes over the $(\rho,\gamma)$ grid. Negative $\Delta$INR and positive $\Delta$Recall@20 at 408 assays favor \method{} (Both). The outlined cell marks the focal setting $(0.6,0.9)$. Absolute performance is reported in Appendix Figure~\ref{fig:sim_absolute}.}
    \label{fig:sim_primary}
\end{figure}

\paragraph{The two transfer mechanisms are useful in different regimes.}
The controlled grid separates direct predictive information in the source profiles from smooth structure that supports representation-level transfer. When source--target association is absent but smooth structure is strong, $(\rho,\gamma)=(0,0.9)$, SPIN-BO (Representation Transfer) reduces INR from $0.0831$ for Target-only BO to $0.0329$, showing that source-supervised geometry can improve target-specific residual modeling even without direct source--target response association. Conversely, when source--target association is strong but smooth structure is absent, $(0.9,0)$, SPIN-BO (Response Transfer) and \method{} (Both) recover all top-20 variants, whereas SPIN-BO (Representation Transfer) recovers only $9.0\%$, indicating that transfer in this regime is driven primarily by the adaptive source-response mean. When neither signal is present, $(0,0)$, \method{} (Both) provides no improvement over Target-only BO. Across the full grid, \method{} lowers mean INR in 18 of 20 conditions, with the two exceptions occurring at $\rho=0$ and $\gamma\leq0.3$. Absolute performance is strongest when both source--target association and smooth structure are high, although stronger smooth structure also improves Target-only BO and therefore narrows the relative gap. Complete transfer-mechanism ablations across all 20 conditions are reported in Appendix Table~\ref{tab:sim_grid_ablations}.

\section{Retrospective Discovery}
\label{sec:real-data}

\paragraph{Dataset and discovery task.}
We evaluate \method{} on the human bZIP deep mutational scan of \citet{bendel2025}, which measures mutant--partner interactions using bindingPCA. Each retrospective campaign fixes a mutant background and a target partner, then searches over single-substitution variants to maximize the recorded pair-level log fold change. The complete target profile is withheld during optimization and used only for retrospective evaluation; querying a variant reveals its target interaction score.

\paragraph{Biologically grouped source panels.}
We evaluate ten partner panels across four mutant backgrounds: BATF2, CEBPB, DDIT3, and JUNB. Partners are grouped by bZIP family membership, sequence similarity, and known interaction biology \citep{vinson2002,amoutzias2007,wingender2018}. This reflects a realistic transfer setting in which source partners would typically be chosen because they are biologically related to the target and therefore more likely to provide informative prior knowledge. Within each panel, we retain variants measured across all partners, yielding candidate libraries of 501--614 variants. Each partner serves in turn as the target, with all remaining panel members used jointly as sources, giving 54 discovery problems with 3--9 source partners. Panel composition and data-processing details are provided in Appendix~\ref{app:real-data}.

\paragraph{Evaluation protocol.}
Each discovery problem uses ten seeds, 20 shared initial target assays, and nine adaptive batches of 20, for a total target budget of 200 assays. We compare \method{} with the same methods used in Section~\ref{sec:simulation}. We report normalized best score, optimum success, Recall@5, and Recall@20. Results are aggregated equally across the ten partner panels; full aggregation details are provided in Appendix~\ref{app:bzip-panels}.

\begin{figure}[t]
\centering
\includegraphics[width=0.94\linewidth]{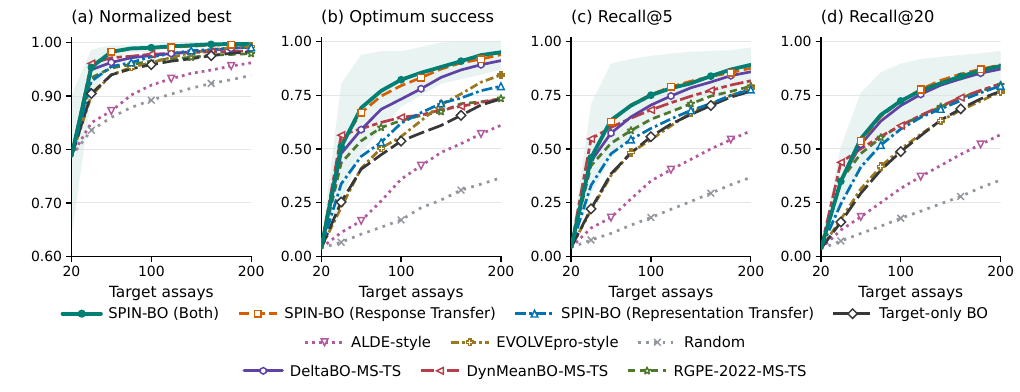}
\caption{\textbf{Multi-source bZIP discovery.}
Curves show equal-panel means for normalized best score, optimum success, Recall@5, and Recall@20 as the target-assay budget increases. Shading shows descriptive 95\% bootstrap intervals for \method{} (Both).}
\label{fig:bzip-discovery}
\end{figure}

\paragraph{Discovery efficiency and hit recovery.}
\method{} improves discovery over Target-only BO throughout the assay trajectory (Figure~\ref{fig:bzip-discovery}). Table~\ref{tab:bzip-main} summarizes multi-source discovery at both 100 and 200 target assays. The advantage is already apparent at 100 target assays: \method{} achieves a mean optimum-success rate of $82.2\%$ versus $53.6\%$ for Target-only BO, with Recall@20 of $72.3\%$ versus $48.8\%$. At this intermediate budget, \method{} (Both) also exceeds DeltaBO-MS-TS (73.2\%), DynMeanBO-MS-TS (64.7\%), and RGPE-2022-MS-TS (63.2\%) in optimum success, and outperforms all three transfer-BO baselines in normalized best score, Recall@5, and Recall@20. At 200 assays, the corresponding optimum-success rates are $95.0\%$ and $73.3\%$, while \method{} recovers $89.1\%$ of the true top 5 variants and $88.7\%$ of the top 20 (Table~\ref{tab:bzip-main}). Among the transfer-BO baselines, DeltaBO reaches 91.1\% optimum success at 200 assays, versus 95.0\% for \method{} (Both); DynMeanBO and RGPE reach 73.2\% and 73.4\%, respectively.

SPIN-BO (Response Transfer) achieves a $93.9\%$ optimum-success rate at 200 assays, indicating that response-level transfer accounts for a substantial portion of the improvement in these bZIP panels. Representation-level transfer is also useful on its own: SPIN-BO (Representation Transfer) outperforms Target-only BO across all four final-budget metrics. Combining the two mechanisms gives \method{} (Both) the highest normalized best score, optimum-success rate, and Recall@5, while SPIN-BO (Response Transfer) attains a slightly higher Recall@20 ($89.2\%$ versus $88.7\%$). Overall, response-level transfer provides most of the gain in this dataset, while representation-level transfer remains independently beneficial and further improves several discovery endpoints when combined with response-level transfer. A complementary single-source analysis shows that \method{} (Both) also improves discovery over Target-only BO when only one source interaction profile is available, indicating that useful transfer can arise even from a single source partner. Full single-source discovery trajectories are reported in Appendix Figure~\ref{fig:bzip-single-source}.

\paragraph{Robustness to biology-agnostic source panels.}
We also examine ten biology-agnostic partner panels with either nine or five sources per target. SPIN-BO consistently outperforms Target-only BO and generally achieves better discovery performance than three additional transfer-BO baselines, although transfer gains are smaller than with biologically grouped sources. Detailed protocols and results appear in Appendix~\ref{app:bzip-random-panels} (Figures~\ref{fig:bzip-random-9v1} and~\ref{fig:bzip-random-5v1}; Tables~\ref{tab:bzip-random-9v1} and~\ref{tab:bzip-random-5v1}).

\paragraph{Biological similarity and retrospective transfer diagnostics.}
We further compare biological similarity, source--target response correlations, landscape smoothness, and discovery gains across the biologically grouped and biology-agnostic settings. Biologically grouped panels exhibit stronger mean response correlation (Pearson: 0.791 versus 0.076--0.077) and smoother target landscapes ($R_{10}=0.482$ versus 0.861). They also achieve larger Optimum Success and Recall gains over Target-only BO, as detailed in Appendix~\ref{app:bzip-biological-diagnostics}.

\paragraph{Incomplete source interaction landscapes.}
The primary bZIP benchmark uses fully observed source profiles. We assess robustness to missing measurements by withholding 30\%, 50\%, or 70\% of source responses under MCAR or MNAR masking and completing each source with a Gaussian process before BO. At 50\% missingness, \method{} (GP) attains 90.3\% (MCAR) and 84.9\% (MNAR) optimum success, versus 95.0\% with complete sources and 73.3\% for Target-only BO. GP completion also exceeds source-mean completion (84.6\% and 80.2\%) and GP-completed DeltaBO, DynMeanBO, and RGPE in optimum success across all six settings. Performance declines with missingness, but substantial gains persist. Details appear in Appendix~\ref{app:sparse-source} (Tables~\ref{tab:sparse-mar-200} and~\ref{tab:sparse-mnar-200}).

\paragraph{Additional PPI systems.}
We also evaluate \method{} on IgG1 Fc--Fc$\gamma$R \citep{keith2025fcgamma} (4,282 mutants; six receptor conditions) and KRAS--effectors/DARPins \citep{weng2024kras} (2,417 mutants; six partners). On IgG1 at 560 assays, \method{} (Both) achieves 83.3\% optimum success versus 66.7\% for DeltaBO and 20.0\% for Target-only BO. On KRAS at 410 assays, its Recall@5 is 82.0\% versus 78.0\% for DeltaBO and 62.7\% for Target-only BO, although final optimum success ties Target-only BO. These gains extend beyond bZIP but vary by metric (Appendix~\ref{app:additional-ppi}; Figures~\ref{fig:igg1-discovery} and~\ref{fig:kras-discovery}; Tables~\ref{tab:igg1-320-560} and~\ref{tab:kras-200-410}).

\begin{table}[t]
  \centering
  \small
  \renewcommand{\arraystretch}{0.90}
  \setlength{\tabcolsep}{3pt}
  \caption{\textbf{Multi-source discovery at 100 and 200 target assays.}
  Equal-panel means across retrospective discovery tasks.
  NB: normalized best; Opt: optimum success;
  R@5/R@20: Recall@5/Recall@20.
  Higher is better; bold marks the best displayed mean
  within each budget, including ties.}
  \label{tab:bzip-main}
  \fitTable{%
\begin{tabular}{@{}l*{8}{r}@{}}
\toprule
& \multicolumn{4}{c}{100 assays}
& \multicolumn{4}{c}{200 assays} \\
\cmidrule(lr){2-5}\cmidrule(l){6-9}
Method
& NB & Opt & R@5 & R@20
& NB & Opt & R@5 & R@20 \\
\midrule
SPIN-BO (Both)
& \textbf{0.990} & \textbf{0.822} & 0.750 & \textbf{0.723}
& \textbf{0.998} & \textbf{0.950} & \textbf{0.891} & 0.887 \\
SPIN-BO (Response Transfer)
& \textbf{0.990} & 0.794 & \textbf{0.753} & \textbf{0.723}
& 0.996 & 0.939 & 0.876 & \textbf{0.892} \\
SPIN-BO (Representation Transfer)
& 0.973 & 0.620 & 0.595 & 0.593
& 0.991 & 0.792 & 0.776 & 0.794 \\
\addlinespace[1pt]
DeltaBO-MS-TS
& 0.976 & 0.732 & 0.704 & 0.702
& 0.991 & 0.911 & 0.859 & 0.872 \\
DynMeanBO-MS-TS
& 0.978 & 0.647 & 0.682 & 0.609
& 0.984 & 0.732 & 0.817 & 0.803 \\
RGPE-2022-MS-TS
& 0.965 & 0.632 & 0.638 & 0.612
& 0.979 & 0.734 & 0.792 & 0.798 \\
\addlinespace[1pt]
Target-only BO
& 0.959 & 0.536 & 0.557 & 0.488
& 0.983 & 0.733 & 0.769 & 0.769 \\
ALDE-style
& 0.920 & 0.360 & 0.352 & 0.316
& 0.962 & 0.610 & 0.584 & 0.567 \\
EVOLVEpro-style
& 0.963 & 0.558 & 0.543 & 0.500
& 0.993 & 0.844 & 0.782 & 0.766 \\
Random
& 0.892 & 0.170 & 0.181 & 0.178
& 0.939 & 0.366 & 0.368 & 0.355 \\
\bottomrule
\end{tabular}
}
\end{table}

\section{Conclusion}
\label{sec:conclusion}

We introduced \method{}, a source-guided Bayesian optimization framework for assay-efficient PPI discovery with existing interaction landscapes from related partners. The key idea is to use source knowledge in two complementary ways: to guide prediction through an adaptively calibrated source-response mean and to inform target-specific residual modeling through a source-supervised protein-pair representation. By combining these components in a unified probabilistic surrogate, \method{} can borrow useful cross-partner information while continuing to adapt to the new target as additional assays are collected. Controlled semi-synthetic experiments demonstrate that response-level and representation-level transfer are useful under different source--target relationships and can provide complementary gains when combined. Retrospective experiments on the human bZIP interaction network further show improved discovery over target-only optimization under limited assay budgets. Comparisons with three additional transfer-BO baselines (DeltaBO, DynMeanBO, and RGPE) further demonstrate that \method{} generally achieves stronger discovery performance under matched source information and target-assay budgets. Supplementary experiments also show that source-wise imputation allows \method{} to operate with incomplete historical source landscapes, although discovery performance declines as missingness becomes severe (Appendix~\ref{app:sparse-source}).

Overall, our results support the use of existing interaction landscapes as reusable knowledge for discovering high-response variants against new partners, rather than treating each target as an independent optimization problem. Extending this framework from the current single-target setting to joint discovery across multiple target partners is a potential direction for future work, where measurements acquired for one target could also inform optimization of others.

\subsection*{AI use statement}

In this work, we used generative AI tools to provide feedback on experimental design and to assist with manuscript writing and revision. We also used generative AI for limited support with code development. All AI-assisted suggestions, code, and text were reviewed and verified by the authors, who made all final scientific and editorial decisions. We take responsibility for the final content of this work, including any material produced with the aid of generative AI.

\subsection*{Reproducibility statement}

To support reproducibility, Section~\ref{sec:method} describes SPIN-BO's response-level and representation-level transfer mechanisms, unified source-guided target surrogate, and fantasy-conditioned batch acquisition. Sections~\ref{sec:simulation} and~\ref{sec:real-data} present the controlled semi-synthetic simulations and retrospective bZIP discovery experiments, including their evaluation protocols. Appendix~\ref{app:method_details} provides implementation details and derivations for response-level calibration, representation learning, unified surrogate fitting and posterior prediction, and batch acquisition. Appendix~\ref{app:simulation} details library construction, landscape generation, transfer ablations, comparison methods, and evaluation metrics. Appendix~\ref{app:real-data} documents bZIP data processing, source-panel construction, and evaluation and aggregation procedures, including the single-source and biology-agnostic analyses. Appendix~\ref{app:sparse-source} details source-wise completion and sparse-source retrospective experiments, while Appendix~\ref{app:additional-ppi} describes the IgG1 and KRAS evaluations.

The code is available at
\url{https://github.com/chenyubi-code/SPIN-BO}.

\begingroup
  \raggedright

\endgroup

\clearpage
\appendix
\raggedbottom

\section{Method Details and Derivations}
\label{app:method_details}

This appendix provides additional details for response-level calibration, representation-level transfer, unified surrogate fitting and posterior prediction, and batch acquisition described in Section~\ref{sec:method}.

\subsection{Response-Level Transfer and Initialization}
\label{app:response_details}

For each mutant $B_m$, recall that $h_m=(1,\widetilde{Y}_{1m}^{\mathcal S},\ldots,\widetilde{Y}_{Sm}^{\mathcal S})^\top$ collects an intercept and its completed source-response covariates across the $S$ source partners. Let $q=S+1$ denote the number of mean coefficients. For an observed target set $O$, let $H_O$ denote the design matrix whose rows are $h_m^\top$ for $m\in O$. The response-level transfer component is therefore $H_O\beta$, with the coefficients $\beta$ recalibrated as target assays accumulate.

To ensure that the source-response mean is identifiable at the start of the campaign, we require the initial design matrix to have full column rank. The initial target set is sampled uniformly without replacement with size $n_0>q$, subject to this rank condition. The same accepted initial target assays are used across matched comparison methods, and all initial assays count toward the target-assay budget.

\subsection{Representation-Level Transfer}
\label{app:representation_details}

As in Section~\ref{sec:representation_transfer}, a partner--mutant pair is represented from pretrained ESM2-650M embeddings as $r(A,B)=[e(A);e(B)]$, where $e(\cdot)$ is obtained from the 33rd layer of \texttt{esm2\_t33\_650M\_UR50D}. The pretrained PLM remains fixed.

Let $\mathcal{D}_{\rm enc}$ denote the source partner--mutant training pairs with genuinely observed source responses only; no imputed responses are used as labels. The encoder $g_\theta$ and a temporary scalar prediction head $q_\psi$ are trained by
\[
(\widehat{\theta},\widehat{\psi})
=
\arg\min_{\theta,\psi}
\frac{1}{|\mathcal{D}_{\rm enc}|}
\sum_{(s,m)\in\mathcal{D}_{\rm enc}}
\left[
Y_{sm}^{\mathcal S}
-
q_\psi\!\left(
g_\theta(r(A_s^{\mathcal S},B_m))
\right)
\right]^2 .
\]

The concatenated PLM input has dimension $2560$, and the encoder uses the architecture $2560\rightarrow128\rightarrow32$ with a GELU activation, followed during training by the scalar linear prediction head. Training uses AdamW with learning rate $10^{-3}$, weight decay $10^{-4}$, and batch size $256$.

After training, the encoder is frozen and the prediction head is discarded. The target--mutant representation is then $z_m=g_{\widehat{\theta}}(r(A^{\mathcal T},B_m))$. Thus, source interaction responses supervise the learned protein-pair geometry, while target responses do not update the representation during optimization.

\subsection{Unified Surrogate Fitting and Posterior Derivation}
\label{app:reml_details}

Section~\ref{sec:surrogate} combines the adaptively calibrated source-response mean with a target-specific GP residual defined in the frozen protein-pair representation. We first give the covariance specification and REML fitting procedure, followed by the posterior expressions used for prediction and acquisition.

The residual GP uses an isotropic Mat\'ern-$5/2$ covariance,
\[
K_\eta(m,m')
=
\tau^2
\left(
1+\sqrt{5}d_{mm'}+\frac{5d_{mm'}^2}{3}
\right)
\exp\!\left(-\sqrt{5}d_{mm'}\right),
\qquad
d_{mm'}
=
\frac{\lVert z_m-z_{m'}\rVert_2}{\ell},
\]
where $\tau^2$ is the residual variance and $\ell$ is the length scale.

Suppose that $n$ target mutants indexed by $O$ have been observed. Let $H$ denote their source-response design matrix, $y\in\mathbb{R}^n$ their observed target responses, and
\[
C_\eta
=
K_{OO}+\sigma_\varepsilon^2 I_n,
\qquad
A_\eta
=
H^\top C_\eta^{-1}H.
\]
Here, $C_\eta$ is the covariance matrix of the observed target responses induced by the target-specific residual GP and observation noise. For fixed covariance parameters $\eta$, the generalized least-squares estimate of the response-level calibration coefficients is
\[
\widehat{\beta}(\eta)
=
A_\eta^{-1}H^\top C_\eta^{-1}y,
\]
which is Equation~\eqref{eq:method_gls}.

Define
\[
P_\eta
=
C_\eta^{-1}
-
C_\eta^{-1}
H A_\eta^{-1}H^\top
C_\eta^{-1}.
\]
The covariance parameters are estimated by maximizing the restricted log likelihood
\[
\ell_R(\eta)
=
-\frac{1}{2}
\left\{
\log|C_\eta|
+
\log|A_\eta|
+
y^\top P_\eta y
+
(n-q)\log(2\pi)
\right\},
\]
where $q$ is the number of columns of $H$. The GLS coefficients are recomputed at each covariance-parameter evaluation.

We next derive the joint posterior over the unmeasured candidate set $U$. All quantities below are evaluated at the fitted covariance parameters, with this dependence suppressed for readability. Define
\[
D_U
=
H_U-K_{UO}C^{-1}H,
\qquad
A
=
H^\top C^{-1}H.
\]
Conditional on $\beta$, Gaussian conditioning gives
\begin{align*}
\mathbb{E}[f_U\mid y,\beta]
&=
K_{UO}C^{-1}y+D_U\beta,\\
\operatorname{Cov}(f_U\mid y,\beta)
&=
K_{UU}-K_{UO}C^{-1}K_{OU}.
\end{align*}

Using the flat prior $p(\beta)\propto1$ for the mean coefficients,
\[
\beta\mid y
\sim
\mathcal{N}
\left(
\widehat{\beta},
A^{-1}
\right).
\]
Applying total expectation and total covariance therefore yields
\[
f_U\mid y
\sim
\mathcal{N}(\mu_U,\Sigma_U),
\]
where
\[
\mu_U
=
H_U\widehat{\beta}
+
K_{UO}C^{-1}
\left(
y-H\widehat{\beta}
\right),
\]
and
\[
\Sigma_U
=
K_{UU}
-
K_{UO}C^{-1}K_{OU}
+
D_UA^{-1}D_U^\top.
\]

The posterior mean combines the adaptively calibrated source-response mean with a correction learned from target residuals. In the posterior covariance, the first two terms give the usual conditional GP covariance, while the final term propagates uncertainty in calibrating the response-level transfer component from the available target measurements.

The predictive distribution is empirical-Bayes: it conditions on the frozen encoder and fitted covariance parameters, while retaining uncertainty in the source-response calibration coefficients. Uncertainty from encoder training and covariance-parameter estimation is not propagated.

For the retrospective bZIP experiments, the covariance parameters are constrained to $\tau\in[10^{-3},10]$, $\ell\in[0.1d_{\rm med},10d_{\rm med}]$, and $\sigma_\varepsilon\in[0.03,2]$, where $d_{\rm med}$ is the median nonzero distance in the frozen representation. The controlled simulations are noiseless and fix $\sigma_\varepsilon=0$.

\subsection{Fantasy-Conditioned Batch Acquisition}
\label{app:fantasy_details}

The joint posterior from Section~\ref{sec:surrogate} is used to construct each batch sequentially. We use fantasy-conditioned Thompson sampling, with the full within-batch procedure detailed here.

Let $V$ denote the set of candidates currently eligible for selection. At each within-batch step, we draw a joint Thompson sample
\[
\widetilde f_V
\sim
\mathcal{N}(\mu_V,\Sigma_V),
\]
and select
\[
m
=
\arg\max_{j\in V}\widetilde f_j
\]
as the next mutant in the batch \citep{russo2016information}. Because the true target response of $m$ is not observed until the entire batch has been assayed, we assign the selected mutant its current posterior mean as a fantasy observation \citep{desautels2014parallel} and condition the predictive distribution before selecting the next batch member.

For a selected mutant $m$ and the remaining candidate set $R$, write $c=\Sigma_{Rm}$ and $v=\Sigma_{mm}$. Under the current predictive distribution, the joint distribution of the remaining latent responses and the planned noisy assay at $m$ is
\[
\begin{pmatrix}
f_R\\
Y_m
\end{pmatrix}
\sim
\mathcal{N}
\left[
\begin{pmatrix}
\mu_R\\
\mu_m
\end{pmatrix},
\begin{pmatrix}
\Sigma_{RR} & c\\
c^\top & v+\widehat{\sigma}_\varepsilon^2
\end{pmatrix}
\right].
\]

Conditioning on the posterior-mean fantasy $Y_m=\mu_m$ gives
\[
\mu^+
=
\mu_R,
\qquad
\Sigma^+
=
\Sigma_{RR}
-
\frac{
\Sigma_{Rm}\Sigma_{mR}
}{
\Sigma_{mm}+\widehat{\sigma}_\varepsilon^2
}.
\]
Because the fantasy value equals the current posterior mean, the predictive mean remains unchanged, while the covariance contracts according to the posterior dependence between the selected mutant and the remaining candidates. In particular, the marginal variance of a remaining candidate $j$ decreases by
\[
\frac{
\Sigma_{jm}^2
}{
\Sigma_{mm}+\widehat{\sigma}_\varepsilon^2
}.
\]

After conditioning, a fresh joint Thompson sample is drawn from $\mathcal{N}(\mu^+,\Sigma^+)$ over the remaining candidates, and its maximizer is selected for the next batch position. Fantasy conditioning and resampling are repeated until the batch is complete. Previously queried mutants and candidates already selected into the current batch are excluded from subsequent selections.

No target outcomes are revealed during within-batch construction. The encoder and covariance parameters remain fixed while the batch is assembled. Once the complete batch has been assayed, the observed target responses are added to the data, the source-response calibration and target-specific residual GP are refitted, and the next BO round begins.

We use this fantasy-conditioned acquisition rule as a practical batch policy and do not rely on standard Thompson-sampling regret guarantees for the deterministic posterior-mean fantasy construction.

\subsection{Ridge-Regularized Source Calibration for Many Source Partners}
\label{app:many_source_regularization}

The unregularized calibration in Appendix~\ref{app:response_details} uses $q=S+1$ mean coefficients and requires $n_0>q$ together with a full-column-rank initial design. With many or highly correlated source profiles, this requirement may increase the number of initial target assays or make $A_\eta=H^\top C_\eta^{-1}H$ poorly conditioned. We describe a ridge-regularized extension of the same source-response mean; the experiments reported in this paper use the unregularized formulation above.

\paragraph{Regularized generalized least squares.}
As in Appendix~\ref{app:reml_details}, let $H\in\mathbb{R}^{n\times q}$ denote the observed target design and $C_\eta=K_{OO}+\sigma_\varepsilon^2 I_n$. Write $H=[\mathbf{1}_n,X]$, where $X\in\mathbb{R}^{n\times S}$ contains the completed source-response covariates, and partition $\beta=(\beta_0,\beta_{1:S}^\top)^\top$. For fixed $\eta$, assume $C_\eta$ is positive definite and define, for $\lambda>0$,
\begin{equation}
\label{eq:many_source_penalized_gls}
\widehat\beta_\lambda(\eta)
=\arg\min_\beta\bigl\{
(y-H\beta)^\top C_\eta^{-1}(y-H\beta)
+\lambda\lVert\beta_{1:S}\rVert_2^2
\bigr\}.
\end{equation}
The intercept is left unpenalized. With $R=\operatorname{diag}(0,I_S)$, differentiating the quadratic objective gives the normal equations
\[
A_{\eta,\lambda}\widehat\beta_\lambda
=H^\top C_\eta^{-1}y,
\qquad
A_{\eta,\lambda}
=H^\top C_\eta^{-1}H+\lambda R,
\]
and hence
\begin{equation}
\label{eq:many_source_ridge_solution}
\boxed{\;
\widehat\beta_\lambda(\eta)
=A_{\eta,\lambda}^{-1}H^\top C_\eta^{-1}y.
\;}
\end{equation}
This is a covariance-weighted ridge extension of Equation~\eqref{eq:method_gls} \citep{hoerl1970ridge}.

\paragraph{Uniqueness without full column rank.}
For any nonzero $u=(a,b^\top)^\top\in\mathbb{R}^{S+1}$, where $b\in\mathbb{R}^S$,
\begin{align*}
u^\top A_{\eta,\lambda}u
&=(a\mathbf{1}_n+Xb)^\top C_\eta^{-1}
  (a\mathbf{1}_n+Xb)+\lambda\lVert b\rVert_2^2.
\end{align*}
If $b\ne0$, the second term is strictly positive; if $b=0$, then $a\ne0$ and the first term equals $a^2\mathbf{1}_n^\top C_\eta^{-1}\mathbf{1}_n>0$. Thus $A_{\eta,\lambda}$ is positive definite for any $X$, including when $S\ge n$ or the source columns are linearly dependent. Equation~\eqref{eq:many_source_ridge_solution} therefore has a unique minimizer without requiring $n>S+1$ or $\operatorname{rank}(H)=S+1$. This establishes well-defined coefficient calibration for any number of sources at a fixed initial assay count, conditional on $C_\eta\succ0$ and $\lambda>0$. When $H$ has full column rank, letting $\lambda\downarrow0$ recovers the unregularized GLS estimator by continuity.

\paragraph{Uncertainty-aware prediction.}
The penalty admits a Gaussian prior interpretation,
\[
p(\beta_0)\propto1,
\qquad
\beta_{1:S}\sim\mathcal N(0,\lambda^{-1}I_S),
\]
independent of the target-specific residual GP. Completing the square in the Gaussian likelihood gives, conditional on $\eta$ and $\lambda$,
\[
\beta\mid y,\eta,\lambda
\sim\mathcal N\bigl(\widehat\beta_\lambda,
                          A_{\eta,\lambda}^{-1}\bigr).
\]
Using the same $D_U=H_U-K_{UO}C_\eta^{-1}H$ as in Appendix~\ref{app:reml_details}, Gaussian conditioning and the laws of total expectation and covariance yield
\begin{align}
\mu_{U,\lambda}
&=H_U\widehat\beta_\lambda
  +K_{UO}C_\eta^{-1}(y-H\widehat\beta_\lambda),
  \label{eq:many_source_posterior_mean}\\
\Sigma_{U,\lambda}
&=K_{UU}-K_{UO}C_\eta^{-1}K_{OU}
  +D_U A_{\eta,\lambda}^{-1}D_U^\top.
  \label{eq:many_source_posterior_cov}
\end{align}
Consequently, $f_U\mid y,\eta,\lambda\sim
\mathcal N(\mu_{U,\lambda},\Sigma_{U,\lambda})$: the last covariance term retains uncertainty in the regularized source coefficients rather than treating their estimates as fixed. For full-rank $H$, these expressions converge to the unregularized posterior in Appendix~\ref{app:reml_details} as $\lambda\downarrow0$.

\paragraph{Covariance-parameter estimation.}
Regularization changes the likelihood used to fit the residual covariance parameters; simply substituting $A_{\eta,\lambda}$ into the original REML expression would not be a valid derivation. Instead, integrating out the Gaussian source coefficients gives
\[
y\mid\beta_0,\eta,\lambda
\sim\mathcal N(\mathbf{1}_n\beta_0,V_{\eta,\lambda}),
\qquad
V_{\eta,\lambda}
=C_\eta+\lambda^{-1}XX^\top.
\]
Define
\[
P_{\eta,\lambda}^{\rm int}
=V_{\eta,\lambda}^{-1}
-V_{\eta,\lambda}^{-1}\mathbf{1}_n
  (\mathbf{1}_n^\top V_{\eta,\lambda}^{-1}\mathbf{1}_n)^{-1}
  \mathbf{1}_n^\top V_{\eta,\lambda}^{-1}.
\]
Integrating out the remaining intercept under its flat prior yields the restricted log marginal likelihood, up to an additive constant,
\begin{align}
\ell_{R,\lambda}(\eta,\lambda)
=-\frac12\Bigl\{&
\log|V_{\eta,\lambda}|
+\log(\mathbf{1}_n^\top V_{\eta,\lambda}^{-1}\mathbf{1}_n)
\nonumber\\
&+y^\top P_{\eta,\lambda}^{\rm int}y
+(n-1)\log(2\pi)\Bigr\}.
\label{eq:many_source_restricted_likelihood}
\end{align}
Indeed, the stated expression follows by completing the square in $\beta_0$ in the normal density with covariance $V_{\eta,\lambda}$ and integrating the resulting univariate Gaussian factor. The expression is well defined for positive-definite $C_\eta$, independently of the number or rank of the source columns. It provides a coherent empirical-Bayes route to fitting $\eta$ and $\lambda$ from observed target assays when sufficient information is available; a nontrivial restricted likelihood requires more than one observation. Equivalently, the Gaussian prior contributes the source-response linear kernel $\lambda^{-1}s_m^\top s_{m'}$ to $K_\eta(m,m')$ \citep{rasmussen2006gpml}.

Thus, ridge regularization removes the \emph{algebraic identifiability constraint} that otherwise ties the initial assay count to $S$, while preserving a Gaussian predictive distribution usable by the same batch-acquisition rule. This guarantee does not imply that arbitrarily many sources improve discovery or that covariance hyperparameters can be accurately learned from arbitrarily few assays. In practice, source covariates should be scaled using source-only information, since a common ridge penalty depends on their units; $\lambda$ must be selected without using unqueried target responses.

\section{Simulation Details}
\label{app:simulation}

This appendix provides additional details on the protein library, semi-synthetic landscape construction, comparison methods, evaluation metrics, and full-grid results for the controlled simulations in Section~\ref{sec:simulation}.

\subsection{Protein Library and Sequence Embeddings}
\label{app:sim_library}

The N-TIMP2 scaffold uses mature residues 1--127 (UniProt P16035, precursor positions 27--153). The seven mutagenized sites are S4, I35, N38, S68, V71, H97, and T99 \citep{sim_arkadash2017,sim_aharon2020}. The library contains one wild type, 133 single mutants, and 7,581 double mutants, giving $M=7{,}715$ candidates.

MMP-10 serves as the target partner, and the remaining eight MMP constructs in Table~\ref{tab:sim_constructs} form the source panel. We use 1,280-dimensional embeddings from the 33rd layer of \texttt{esm2\_t33\_650M\_UR50D} \citep{lin2023esm}. Mutant embeddings are obtained by averaging the seven designated interface positions, while partner embeddings are averaged over all construct residues.

\begin{table}[t]
\centering\small
\caption{\textbf{Human protein constructs used in the controlled simulations.}
Intervals are one-based UniProt precursor positions.}
\label{tab:sim_constructs}
\begin{tabular}{llllr}
\toprule
Role & Protein & UniProt & Interval & Length\\
\midrule
Scaffold & N-TIMP2 & P16035 & 27--153 & 127\\
Target & MMP-10 & P09238 & 99--263 & 165\\
Source & MMP-1 & P03956 & 100--269 & 170\\
Source & MMP-2 & P08253 & 110--449 & 340\\
Source & MMP-3 & P08254 & 100--272 & 173\\
Source & MMP-7 & P09237 & 95--267 & 173\\
Source & MMP-8 & P22894 & 101--262 & 162\\
Source & MMP-9 & P14780 & 107--443 & 337\\
Source & MMP-13 & P45452 & 104--268 & 165\\
Source & MMP-14 & P50281 & 112--287 & 176\\
\bottomrule
\end{tabular}
\end{table}

\FloatBarrier

\subsection{Controlled Landscape Generation}
\label{app:sim_generator}

The semi-synthetic generator is designed to vary the information available to response-level and representation-level transfer independently. We center the mutant embedding matrix, retain 64 principal components, and use standardized PC4, PC8, and PC12 as three generating coordinates $\xi_m\in\mathbb{R}^3$. These coordinates are fixed before landscape generation and are hidden from all optimization methods.

For each landscape, smooth response components are generated from 32 random cosine features \citep{sim_rahimi2007},
\begin{equation}
\phi_r(\xi_m)
=
\cos(\omega_r^\top\xi_m+b_r),
\qquad
\omega_r\sim\mathcal{N}(0,1.5^2I_3),
\qquad
b_r\sim\operatorname{Unif}(0,2\pi).
\label{eq:sim_spectral}
\end{equation}
Nine smooth profiles are formed as independent random linear combinations of these features and then centered and orthogonalized to obtain $g_0,\ldots,g_8$ with zero mean and unit variance. Independent Gaussian candidate-level profiles are similarly orthogonalized to obtain $v_0,\ldots,v_8$, with the smooth and unstructured components mutually orthogonal.

The final target and source landscapes follow Equation~\eqref{eq:sim_generator}. Because the smooth and unstructured components are standardized and orthogonal, $\gamma$ determines the fraction of response variation attributable to the smooth ESM-aligned component, while $\rho_s=\operatorname{Corr}_M(f_s,f_T)$ determines the source--target response association. For each $(\rho,\gamma)$ condition, two sources are assigned $\rho_s=\rho$ and the remaining six $\rho_s=0$, as in Section~\ref{sec:simulation}. Thus, $\rho$ primarily controls the information available for response-level transfer, whereas $\gamma$ controls the smooth structure that can support representation-level transfer. Source correlations are assigned independently of partner-sequence similarity.

\FloatBarrier
\subsection{Transfer Ablations and Comparison Methods}
\label{app:sim_encoder}

Representation learning follows Section~\ref{sec:representation_transfer} and Appendix~\ref{app:representation_details}. Simulation-specific preprocessing centers and scales mutant and partner embeddings using statistics computed from the source data. A fixed set of 4,096 candidates is used for encoder training, and the encoder is trained for 100 AdamW epochs before being frozen for target optimization.

Table~\ref{tab:sim_ablations} summarizes the four matched GP variants used to isolate response-level and representation-level transfer. The variants differ only in whether the adaptive source-response mean is retained and whether the frozen source-supervised encoder defines the residual geometry.

\begin{table}[t]
\centering\small
\caption{\textbf{Transfer mechanisms retained by the matched GP variants.}}
\label{tab:sim_ablations}
\begin{tabularx}{\linewidth}{@{}l>{\raggedright\arraybackslash}X>{\raggedright\arraybackslash}X@{}}
\toprule
Method & Target mean & Residual geometry\\
\midrule
Target-only BO
& Intercept only
& Raw ESM2\\
SPIN-BO (Response Transfer)
& Adaptive source-response mean
& Raw ESM2\\
SPIN-BO (Representation Transfer)
& Intercept only
& Frozen source encoder\\
\method{} (Both)
& Adaptive source-response mean
& Frozen source encoder\\
\bottomrule
\end{tabularx}
\end{table}

All four GP variants use the same target-specific residual GP, fitting procedure, and batch acquisition rule described in Section~\ref{sec:method}. Simulation responses are noiseless, so $\sigma_\varepsilon=0$.

As external target-only comparators, ALDE-style \citep{yang2025} uses one-hot mutation features with an ensemble neural predictor and uncertainty-aware batch selection, whereas EVOLVEpro-style \citep{jiang2025} uses ESM2 mutant embeddings with a random-forest predictor and selects candidates with the highest predicted responses. Random search samples unmeasured candidates uniformly without replacement. These three comparators use only target measurements collected during the campaign.

\paragraph{Source-aware transfer-BO comparators.} Three additional baselines are adapted to the aligned multi-source setting. \textbf{DeltaBO-MS-TS} \citep{lin2026deltabo} constructs a fixed, equally weighted aggregate of source Gaussian-process predictions and fits a target-specific difference GP; source predictive uncertainty contributes to the discrepancy GP training noise. \textbf{DynMeanBO-MS-TS} \citep{qu2026} forms an equal mixture of source-wise rank-derived probability priors and incorporates this prior into the target GP mean with exponential decay as the number of acquired target assays grows. \textbf{RGPE-2022-MS-TS} \citep{feurer2022} ensembles source and target GPs using 1,000 bootstrap ranking-loss comparisons, target leave-one-out predictions, probabilistic source pruning, and squared-weight covariance aggregation. These are matched-protocol adaptations, not unmodified original implementations: all use the available source bank and raw mutant ESM2 geometry, share the initial target assays, and apply the same fantasy-conditioned joint batch Thompson-sampling policy. In the noiseless simulations, source candidate responses are known directly, while target outcomes are revealed only after each batch.

\subsection{Evaluation Metrics}
\label{app:sim_metrics}

We evaluate both discovery speed and recovery of high-response variants. Let $O_n$ denote the set of target variants assayed by target budget $n$, and let $f_T(m)$ denote the target response of candidate $m$.

\paragraph{Normalized regret.}
At target budget $n$, normalized regret is
\[
\widetilde r_n
=
\frac{
\max_m f_T(m)-\max_{m\in O_n}f_T(m)
}{
\max_m f_T(m)-\min_m f_T(m)
}.
\]
It equals zero once a global optimum has been assayed, while larger values indicate that the best variant discovered so far remains farther from the optimum.

\paragraph{Integrated normalized regret.}
Integrated normalized regret (INR) summarizes the full discovery trajectory from the initial budget $n_0=24$ to the final budget $B_{\mathrm{tot}}=408$:
\[
\mathrm{INR}
=
\frac{1}{B_{\mathrm{tot}}-n_0}
\int_{n_0}^{B_{\mathrm{tot}}}
\widetilde r(n)\,dn.
\]
Lower INR indicates earlier discovery of high-response variants over the course of the campaign.

\paragraph{Optimum success.}
Let
\[
\mathcal{M}^{\star}
=
\arg\max_m f_T(m)
\]
denote the set of global optima. For a collection of evaluation runs $\mathcal{R}$, optimum success at budget $n$ is
\[
\mathrm{OptSuccess}(n)
=
\frac{1}{|\mathcal{R}|}
\sum_{r\in\mathcal{R}}
\mathbb{I}
\left\{
O_n^{(r)}\cap\mathcal{M}^{\star}\neq\varnothing
\right\}.
\]
Thus, optimum success is the proportion of campaigns that have discovered at least one global optimum by budget $n$.

\paragraph{Recall@K.}
Let $\mathcal{T}_K$ denote the set of the $K$ highest-response target variants. For a run evaluated at budget $n$,
\[
\mathrm{Recall@}K(n)
=
\frac{|O_n\cap\mathcal{T}_K|}{K}.
\]
We report Recall@20 in the controlled simulations at intermediate and final assay budgets.

\subsection{Full-Grid Evaluation}
\label{app:sim_evaluation}

The campaign protocol follows Section~\ref{sec:simulation}. Each $(\rho,\gamma)$ condition uses five independently generated landscapes and two optimization runs per landscape. The two runs are first averaged within each landscape, after which we report the mean and standard error across the five landscapes.

\begin{figure}[t]
\centering
\includegraphics[width=\linewidth]{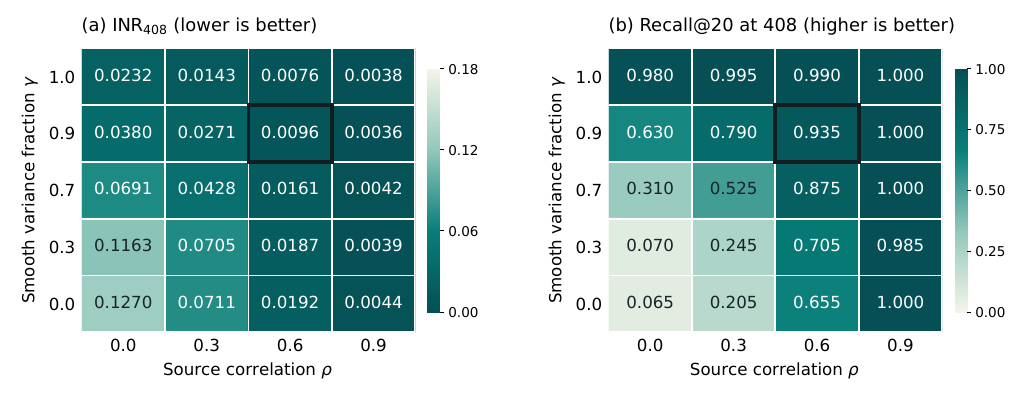}
\caption{\textbf{Absolute \method{} (Both) performance.}
Mean INR and Recall@20 at 408 assays across five landscapes over the $(\rho,\gamma)$ grid. The focal condition $(0.6,0.9)$ is outlined.}
\label{fig:sim_absolute}
\end{figure}

Figure~\ref{fig:sim_absolute} shows the absolute performance of \method{} (Both) over the full $(\rho,\gamma)$ grid. Absolute discovery generally improves as either source--target response association or smooth ESM-aligned structure becomes more informative, with the strongest performance occurring when both are high.

Table~\ref{tab:sim_grid_ablations} reports INR, optimum success, and Recall@20 for the four matched GP variants across all 20 simulation conditions. The full grid supports the main-text interpretation: response-level transfer becomes more informative as source--target response association increases, whereas representation-level transfer is most useful when substantial smooth ESM-aligned structure is available. Their combination provides complementary gains in regimes where both forms of information are informative.

\begin{table}[p]
\centering\footnotesize
\setlength{\tabcolsep}{5pt}
\renewcommand{\arraystretch}{1.0}
\caption{\textbf{Transfer-mechanism ablations across all 20 $(\rho,\gamma)$ combinations.} Entries are mean (SE) across five landscapes, after averaging two runs per landscape. INR integrates budgets 24--408; optimum success is the fraction of campaigns finding the global optimum by 408 assays; Recall@20 is the fraction of the top 20 candidates observed by 200 or 408 assays. Bold marks the best mean among the four GP variants, including ties at the displayed precision.}
\label{tab:sim_grid_ablations}
\begin{tabular*}{1\linewidth}{@{\extracolsep{\fill}}cccccc@{}}
\toprule
\multicolumn{6}{l}{\textbf{(a) INR $\downarrow$}} \\[3pt]
$\rho$ & $\gamma$ & \shortstack{\method{}\\(Both)} & \shortstack{SPIN-BO\\(Response Transfer)} & \shortstack{SPIN-BO\\(Representation Transfer)} & \shortstack{Target-only BO} \\
\midrule
$0.0$ & $0.0$ & $0.1270\;(0.0207)$ & $0.1227\;(0.0096)$ & $\mathbf{0.1151}\;(0.0095)$ & $0.1169\;(0.0171)$ \\
 & $0.3$ & $0.1163\;(0.0275)$ & $0.1064\;(0.0117)$ & $0.1383\;(0.0092)$ & $\mathbf{0.1014}\;(0.0204)$ \\
 & $0.7$ & $0.0691\;(0.0094)$ & $0.0931\;(0.0150)$ & $\mathbf{0.0608}\;(0.0152)$ & $0.0910\;(0.0125)$ \\
 & $0.9$ & $0.0380\;(0.0046)$ & $0.0795\;(0.0154)$ & $\mathbf{0.0329}\;(0.0054)$ & $0.0831\;(0.0134)$ \\
 & $1.0$ & $\mathbf{0.0232}\;(0.0045)$ & $0.0872\;(0.0230)$ & $0.0238\;(0.0060)$ & $0.0592\;(0.0146)$ \\
\addlinespace[3pt]
$0.3$ & $0.0$ & $\mathbf{0.0711}\;(0.0081)$ & $0.0835\;(0.0070)$ & $0.1027\;(0.0178)$ & $0.1169\;(0.0171)$ \\
 & $0.3$ & $\mathbf{0.0705}\;(0.0142)$ & $0.0736\;(0.0111)$ & $0.1123\;(0.0146)$ & $0.1014\;(0.0204)$ \\
 & $0.7$ & $\mathbf{0.0428}\;(0.0085)$ & $0.0649\;(0.0039)$ & $0.0606\;(0.0098)$ & $0.0910\;(0.0125)$ \\
 & $0.9$ & $\mathbf{0.0271}\;(0.0042)$ & $0.0543\;(0.0066)$ & $0.0459\;(0.0107)$ & $0.0831\;(0.0134)$ \\
 & $1.0$ & $\mathbf{0.0143}\;(0.0024)$ & $0.0444\;(0.0039)$ & $0.0227\;(0.0059)$ & $0.0592\;(0.0146)$ \\
\addlinespace[3pt]
$0.6$ & $0.0$ & $\mathbf{0.0192}\;(0.0054)$ & $0.0233\;(0.0089)$ & $0.1358\;(0.0156)$ & $0.1169\;(0.0171)$ \\
 & $0.3$ & $0.0187\;(0.0058)$ & $\mathbf{0.0171}\;(0.0046)$ & $0.1091\;(0.0110)$ & $0.1014\;(0.0204)$ \\
 & $0.7$ & $\mathbf{0.0161}\;(0.0069)$ & $0.0180\;(0.0049)$ & $0.0670\;(0.0079)$ & $0.0910\;(0.0125)$ \\
 & $0.9$ & $\mathbf{0.0096}\;(0.0018)$ & $0.0138\;(0.0011)$ & $0.0347\;(0.0052)$ & $0.0831\;(0.0134)$ \\
 & $1.0$ & $\mathbf{0.0076}\;(0.0015)$ & $0.0133\;(0.0026)$ & $0.0217\;(0.0066)$ & $0.0592\;(0.0146)$ \\
\addlinespace[3pt]
$0.9$ & $0.0$ & $0.0044\;(0.0002)$ & $\mathbf{0.0041}\;(0.0003)$ & $0.1165\;(0.0150)$ & $0.1169\;(0.0171)$ \\
 & $0.3$ & $\mathbf{0.0039}\;(0.0005)$ & $0.0040\;(0.0005)$ & $0.1092\;(0.0142)$ & $0.1014\;(0.0204)$ \\
 & $0.7$ & $\mathbf{0.0042}\;(0.0004)$ & $\mathbf{0.0042}\;(0.0007)$ & $0.0575\;(0.0084)$ & $0.0910\;(0.0125)$ \\
 & $0.9$ & $\mathbf{0.0036}\;(0.0005)$ & $0.0038\;(0.0005)$ & $0.0414\;(0.0092)$ & $0.0831\;(0.0134)$ \\
 & $1.0$ & $\mathbf{0.0038}\;(0.0004)$ & $0.0040\;(0.0003)$ & $0.0226\;(0.0066)$ & $0.0592\;(0.0146)$ \\
\midrule
\addlinespace[3pt]
\multicolumn{6}{l}{\textbf{(b) Optimum success at 408 assays $\uparrow$}} \\[3pt]
$\rho$ & $\gamma$ & \shortstack{\method{}\\(Both)} & \shortstack{SPIN-BO\\(Response Transfer)} & \shortstack{SPIN-BO\\(Representation Transfer)} & \shortstack{Target-only BO} \\
\midrule
$0.0$ & $0.0$ & $\mathbf{0.100}\;(0.100)$ & $0.000\;(0.000)$ & $\mathbf{0.100}\;(0.100)$ & $\mathbf{0.100}\;(0.100)$ \\
 & $0.3$ & $\mathbf{0.300}\;(0.200)$ & $0.000\;(0.000)$ & $0.000\;(0.000)$ & $0.100\;(0.100)$ \\
 & $0.7$ & $0.200\;(0.200)$ & $0.100\;(0.100)$ & $\mathbf{0.500}\;(0.224)$ & $0.100\;(0.100)$ \\
 & $0.9$ & $0.700\;(0.122)$ & $0.000\;(0.000)$ & $\mathbf{0.900}\;(0.100)$ & $0.000\;(0.000)$ \\
 & $1.0$ & $\mathbf{1.000}\;(0.000)$ & $0.200\;(0.122)$ & $\mathbf{1.000}\;(0.000)$ & $0.100\;(0.100)$ \\
\addlinespace[3pt]
$0.3$ & $0.0$ & $\mathbf{0.300}\;(0.200)$ & $0.100\;(0.100)$ & $0.100\;(0.100)$ & $0.100\;(0.100)$ \\
 & $0.3$ & $\mathbf{0.400}\;(0.187)$ & $\mathbf{0.400}\;(0.187)$ & $0.100\;(0.100)$ & $0.100\;(0.100)$ \\
 & $0.7$ & $\mathbf{0.700}\;(0.200)$ & $0.100\;(0.100)$ & $0.400\;(0.187)$ & $0.100\;(0.100)$ \\
 & $0.9$ & $\mathbf{1.000}\;(0.000)$ & $0.200\;(0.200)$ & $0.800\;(0.122)$ & $0.000\;(0.000)$ \\
 & $1.0$ & $\mathbf{1.000}\;(0.000)$ & $0.600\;(0.187)$ & $0.800\;(0.200)$ & $0.100\;(0.100)$ \\
\addlinespace[3pt]
$0.6$ & $0.0$ & $\mathbf{0.800}\;(0.122)$ & $0.600\;(0.245)$ & $0.000\;(0.000)$ & $0.100\;(0.100)$ \\
 & $0.3$ & $\mathbf{1.000}\;(0.000)$ & $\mathbf{1.000}\;(0.000)$ & $0.100\;(0.100)$ & $0.100\;(0.100)$ \\
 & $0.7$ & $\mathbf{1.000}\;(0.000)$ & $\mathbf{1.000}\;(0.000)$ & $0.600\;(0.245)$ & $0.100\;(0.100)$ \\
 & $0.9$ & $\mathbf{1.000}\;(0.000)$ & $0.700\;(0.200)$ & $0.600\;(0.245)$ & $0.000\;(0.000)$ \\
 & $1.0$ & $\mathbf{1.000}\;(0.000)$ & $\mathbf{1.000}\;(0.000)$ & $\mathbf{1.000}\;(0.000)$ & $0.100\;(0.100)$ \\
\addlinespace[3pt]
$0.9$ & $0.0$ & $\mathbf{1.000}\;(0.000)$ & $\mathbf{1.000}\;(0.000)$ & $0.000\;(0.000)$ & $0.100\;(0.100)$ \\
 & $0.3$ & $\mathbf{1.000}\;(0.000)$ & $\mathbf{1.000}\;(0.000)$ & $0.100\;(0.100)$ & $0.100\;(0.100)$ \\
 & $0.7$ & $\mathbf{1.000}\;(0.000)$ & $\mathbf{1.000}\;(0.000)$ & $0.600\;(0.187)$ & $0.100\;(0.100)$ \\
 & $0.9$ & $\mathbf{1.000}\;(0.000)$ & $\mathbf{1.000}\;(0.000)$ & $0.500\;(0.224)$ & $0.000\;(0.000)$ \\
 & $1.0$ & $\mathbf{1.000}\;(0.000)$ & $\mathbf{1.000}\;(0.000)$ & $0.900\;(0.100)$ & $0.100\;(0.100)$ \\
\bottomrule
\end{tabular*}
\end{table}
\begin{table}[p]
\centering\footnotesize
\setlength{\tabcolsep}{5pt}
\renewcommand{\arraystretch}{1.0}
\parbox{\linewidth}{Table~\ref{tab:sim_grid_ablations} (continued). \textbf{Transfer-mechanism ablations across all 20 $(\rho,\gamma)$ combinations.} Entries are mean (SE); bold marks the best mean among the four GP variants, including ties at the displayed precision.}\par\vspace{10pt}
\begin{tabular*}{\linewidth}{@{\extracolsep{\fill}}cccccc@{}}
\toprule
\multicolumn{6}{l}{\textbf{(c) Recall@20 at 200 assays $\uparrow$}} \\[3pt]
$\rho$ & $\gamma$ & \shortstack{\method{}\\(Both)} & \shortstack{SPIN-BO\\(Response Transfer)} & \shortstack{SPIN-BO\\(Representation Transfer)} & \shortstack{Target-only BO} \\
\midrule
$0.0$ & $0.0$ & $0.045\;(0.027)$ & $\mathbf{0.050}\;(0.014)$ & $0.030\;(0.005)$ & $0.045\;(0.015)$ \\
 & $0.3$ & $0.040\;(0.019)$ & $0.040\;(0.017)$ & $0.010\;(0.006)$ & $\mathbf{0.045}\;(0.017)$ \\
 & $0.7$ & $0.145\;(0.072)$ & $0.050\;(0.008)$ & $\mathbf{0.170}\;(0.061)$ & $0.045\;(0.012)$ \\
 & $0.9$ & $\mathbf{0.335}\;(0.088)$ & $0.045\;(0.022)$ & $0.255\;(0.035)$ & $0.035\;(0.010)$ \\
 & $1.0$ & $\mathbf{0.645}\;(0.096)$ & $0.055\;(0.032)$ & $0.490\;(0.081)$ & $0.055\;(0.012)$ \\
\addlinespace[3pt]
$0.3$ & $0.0$ & $\mathbf{0.095}\;(0.009)$ & $0.085\;(0.019)$ & $0.040\;(0.017)$ & $0.045\;(0.015)$ \\
 & $0.3$ & $\mathbf{0.115}\;(0.026)$ & $0.090\;(0.017)$ & $0.040\;(0.006)$ & $0.045\;(0.017)$ \\
 & $0.7$ & $\mathbf{0.295}\;(0.060)$ & $0.120\;(0.020)$ & $0.130\;(0.056)$ & $0.045\;(0.012)$ \\
 & $0.9$ & $\mathbf{0.485}\;(0.075)$ & $0.170\;(0.051)$ & $0.250\;(0.085)$ & $0.035\;(0.010)$ \\
 & $1.0$ & $\mathbf{0.820}\;(0.025)$ & $0.160\;(0.059)$ & $0.550\;(0.114)$ & $0.055\;(0.012)$ \\
\addlinespace[3pt]
$0.6$ & $0.0$ & $0.485\;(0.046)$ & $\mathbf{0.530}\;(0.051)$ & $0.025\;(0.008)$ & $0.045\;(0.015)$ \\
 & $0.3$ & $0.490\;(0.026)$ & $\mathbf{0.500}\;(0.044)$ & $0.055\;(0.009)$ & $0.045\;(0.017)$ \\
 & $0.7$ & $\mathbf{0.670}\;(0.079)$ & $0.575\;(0.085)$ & $0.125\;(0.025)$ & $0.045\;(0.012)$ \\
 & $0.9$ & $\mathbf{0.810}\;(0.066)$ & $0.655\;(0.106)$ & $0.350\;(0.093)$ & $0.035\;(0.010)$ \\
 & $1.0$ & $\mathbf{0.975}\;(0.025)$ & $0.735\;(0.115)$ & $0.580\;(0.120)$ & $0.055\;(0.012)$ \\
\addlinespace[3pt]
$0.9$ & $0.0$ & $0.965\;(0.019)$ & $\mathbf{0.970}\;(0.020)$ & $0.060\;(0.017)$ & $0.045\;(0.015)$ \\
 & $0.3$ & $0.975\;(0.019)$ & $\mathbf{0.980}\;(0.020)$ & $0.040\;(0.017)$ & $0.045\;(0.017)$ \\
 & $0.7$ & $\mathbf{0.985}\;(0.006)$ & $0.980\;(0.012)$ & $0.185\;(0.030)$ & $0.045\;(0.012)$ \\
 & $0.9$ & $\mathbf{1.000}\;(0.000)$ & $\mathbf{1.000}\;(0.000)$ & $0.290\;(0.105)$ & $0.035\;(0.010)$ \\
 & $1.0$ & $\mathbf{1.000}\;(0.000)$ & $\mathbf{1.000}\;(0.000)$ & $0.575\;(0.103)$ & $0.055\;(0.012)$ \\
\midrule
\addlinespace[3pt]
\multicolumn{6}{l}{\textbf{(d) Recall@20 at 408 assays $\uparrow$}} \\[3pt]
$\rho$ & $\gamma$ & \shortstack{\method{}\\(Both)} & \shortstack{SPIN-BO\\(Response Transfer)} & \shortstack{SPIN-BO\\(Representation Transfer)} & \shortstack{Target-only BO} \\
\midrule
$0.0$ & $0.0$ & $0.065\;(0.022)$ & $\mathbf{0.070}\;(0.017)$ & $\mathbf{0.070}\;(0.009)$ & $\mathbf{0.070}\;(0.017)$ \\
 & $0.3$ & $0.070\;(0.018)$ & $\mathbf{0.095}\;(0.015)$ & $0.035\;(0.023)$ & $0.070\;(0.017)$ \\
 & $0.7$ & $0.310\;(0.090)$ & $0.115\;(0.015)$ & $\mathbf{0.330}\;(0.076)$ & $0.120\;(0.017)$ \\
 & $0.9$ & $0.630\;(0.096)$ & $0.205\;(0.050)$ & $\mathbf{0.650}\;(0.063)$ & $0.105\;(0.012)$ \\
 & $1.0$ & $\mathbf{0.980}\;(0.015)$ & $0.105\;(0.041)$ & $0.885\;(0.053)$ & $0.130\;(0.028)$ \\
\addlinespace[3pt]
$0.3$ & $0.0$ & $\mathbf{0.205}\;(0.030)$ & $\mathbf{0.205}\;(0.042)$ & $0.070\;(0.017)$ & $0.070\;(0.017)$ \\
 & $0.3$ & $\mathbf{0.245}\;(0.033)$ & $0.170\;(0.029)$ & $0.075\;(0.008)$ & $0.070\;(0.017)$ \\
 & $0.7$ & $\mathbf{0.525}\;(0.085)$ & $0.280\;(0.041)$ & $0.360\;(0.095)$ & $0.120\;(0.017)$ \\
 & $0.9$ & $\mathbf{0.790}\;(0.061)$ & $0.345\;(0.073)$ & $0.570\;(0.083)$ & $0.105\;(0.012)$ \\
 & $1.0$ & $\mathbf{0.995}\;(0.005)$ & $0.510\;(0.097)$ & $0.870\;(0.083)$ & $0.130\;(0.028)$ \\
\addlinespace[3pt]
$0.6$ & $0.0$ & $0.655\;(0.053)$ & $\mathbf{0.705}\;(0.044)$ & $0.055\;(0.005)$ & $0.070\;(0.017)$ \\
 & $0.3$ & $0.705\;(0.052)$ & $\mathbf{0.720}\;(0.035)$ & $0.090\;(0.017)$ & $0.070\;(0.017)$ \\
 & $0.7$ & $\mathbf{0.875}\;(0.037)$ & $0.825\;(0.091)$ & $0.365\;(0.090)$ & $0.120\;(0.017)$ \\
 & $0.9$ & $\mathbf{0.935}\;(0.030)$ & $0.880\;(0.084)$ & $0.550\;(0.084)$ & $0.105\;(0.012)$ \\
 & $1.0$ & $\mathbf{0.990}\;(0.010)$ & $0.930\;(0.047)$ & $0.925\;(0.047)$ & $0.130\;(0.028)$ \\
\addlinespace[3pt]
$0.9$ & $0.0$ & $\mathbf{1.000}\;(0.000)$ & $\mathbf{1.000}\;(0.000)$ & $0.090\;(0.015)$ & $0.070\;(0.017)$ \\
 & $0.3$ & $0.985\;(0.015)$ & $\mathbf{0.995}\;(0.005)$ & $0.090\;(0.019)$ & $0.070\;(0.017)$ \\
 & $0.7$ & $\mathbf{1.000}\;(0.000)$ & $\mathbf{1.000}\;(0.000)$ & $0.400\;(0.075)$ & $0.120\;(0.017)$ \\
 & $0.9$ & $\mathbf{1.000}\;(0.000)$ & $\mathbf{1.000}\;(0.000)$ & $0.620\;(0.077)$ & $0.105\;(0.012)$ \\
 & $1.0$ & $\mathbf{1.000}\;(0.000)$ & $\mathbf{1.000}\;(0.000)$ & $0.870\;(0.081)$ & $0.130\;(0.028)$ \\
\bottomrule
\end{tabular*}
\end{table}

\section{Retrospective bZIP Evaluation}
\label{app:real-data}

This appendix provides additional details on data processing, biologically grouped source panels, evaluation and aggregation procedures, and the complementary single-source and biology-agnostic analyses for the retrospective bZIP experiments in Section~\ref{sec:real-data}.

\subsection{Assay Data and Candidate Libraries}
\label{app:bzip-data}

We use the human bZIP bindingPCA dataset of \citet{bendel2025}, based on the authors' supplementary Table~S1. We retain expected, non-chimeric bait constructs with a single standard-amino-acid substitution, valid bait and partner sequences, and finite pair-level \texttt{logFC}. Following the original coverage rule, all three input read counts must exceed 10 and all output counts must be positive. The published \texttt{logFC} is used directly as the interaction response, without additional significance filtering, imputation, or partner-wise centering. This describes the primary full-coverage benchmark; Appendix~\ref{app:sparse-source} separately introduces simulated source missingness and imputation.

For each mutant background and partner panel, the candidate library contains variants with retained measurements across all partners in that panel. When one partner is treated as the target, its complete interaction profile is withheld during optimization and used only for retrospective evaluation; individual target responses are revealed only when queried. The remaining partner profiles are available throughout the campaign as source knowledge.

\subsection{Biologically Grouped Source Panels and Evaluation Setup}
\label{app:bzip-panels}

The primary retrospective analysis uses biologically grouped source panels defined using bZIP family membership, dimerization classes, sequence relationships, and known interaction biology \citep{wingender2018,vinson2002,amoutzias2007}. We distinguish three qualitative levels of biological support for source selection: close subfamily relationships (H; e.g., core C/EBP or Jun paralogs), broader family or conserved-domain relationships (M; e.g., extended C/EBP and Fos-related pairs), and shared interaction-network biology (L; e.g., Jun--Fos). These criteria can guide source selection before target assays. The C/EBP groups contain combinations of CEBPA, CEBPB, CEBPD, CEBPE, CEBPG, and DDIT3; the Fos-related group contains FOS, FOSB, FOSL1, FOSL2, ATF3, and JDP2; and the AP-1/Jun/ATF2 group contains JUN, JUNB, JUND, FOS-family members, ATF2, ATF7, and CREB5.

The evaluation uses ten panels across BATF2, CEBPB, DDIT3, and JUNB mutant backgrounds (Table~\ref{tab:bzip-inventory}). Within each panel, each partner serves once as the target and all remaining panel members are used jointly as sources, giving 54 multi-source discovery problems with 3--9 source partners.

\begin{table}[t]
\centering\small
\caption{\textbf{Evaluated biologically grouped bZIP panels.}
Each candidate library contains variants measured across all partners in the corresponding
panel.}
\label{tab:bzip-inventory}
\begin{tabular}{llrr}
\toprule
Background & Partner panel & Partners & Mutants \\
\midrule
BATF2 & C/EBP full & 6 & 504 \\
BATF2 & C/EBP extended & 4 & 585 \\
CEBPB & C/EBP core & 4 & 571 \\
CEBPB & C/EBP full & 6 & 534 \\
CEBPB & C/EBP extended & 4 & 614 \\
DDIT3 & C/EBP core & 4 & 533 \\
DDIT3 & C/EBP full & 6 & 501 \\
DDIT3 & C/EBP extended & 4 & 569 \\
JUNB & AP-1 / Jun / ATF2 & 10 & 545 \\
JUNB & Fos-related & 6 & 552 \\
\bottomrule
\end{tabular}
\end{table}

Campaign settings follow Section~\ref{sec:real-data}. Each discovery problem uses ten seeds, 20 shared initial target assays, and nine adaptive batches of 20, for a total target budget of 200 assays. We use the same comparison methods as in Section~\ref{sec:simulation}, with model fitting following Section~\ref{sec:method}. Results are first averaged over seeds within each target problem, then over target problems within each panel, and finally equally across the ten panels. The descriptive 95\% intervals in Figures~\ref{fig:bzip-discovery} and \ref{fig:bzip-single-source} are obtained by bootstrap resampling the four mutant-background clusters.

\subsection{Single-Source Discovery}
\label{app:bzip-single-source}

The primary multi-source analysis asks how several related interaction profiles can guide discovery for a new target. We additionally consider the more limited setting in which only one source interaction profile is available. Every ordered source--target pair within the same ten biologically grouped panels defines a discovery problem, giving 270 single-source problems. Candidate libraries, target-assay budgets, comparison methods, and aggregation procedures otherwise follow the multi-source evaluation.

\begin{figure}[t]
\centering
\includegraphics[width=0.98\linewidth]{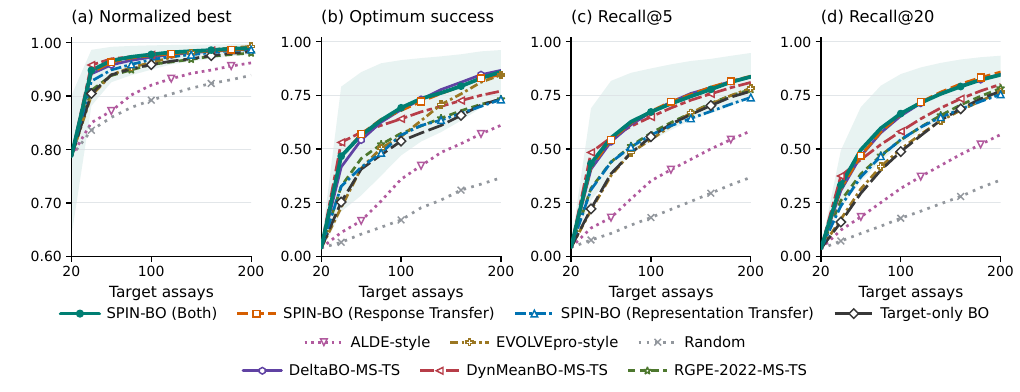}
\caption{\textbf{Single-source bZIP discovery.} Curves show equal-panel means for normalized best score, optimum success, Recall@5, and Recall@20 as the target-assay budget increases. Shading shows descriptive 95\% bootstrap intervals for \method{} (Both).}
\label{fig:bzip-single-source}
\end{figure}

With one source partner, \method{} (Both) improves discovery over Target-only BO throughout the assay trajectory (Figure~\ref{fig:bzip-single-source}). Table~\ref{tab:bzip-single-source-200} summarizes single-source discovery at both 100 and 200 target assays. At 100 assays, \method{} (Both) achieves 69.2\% optimum success and 66.5\% Recall@20, versus 53.6\% and 48.8\% for Target-only BO. It also exceeds DeltaBO-MS-TS (68.3\%), DynMeanBO-MS-TS (64.0\%), and RGPE-2022-MS-TS (57.3\%) in optimum success, attaining the highest normalized best score and Recall@20, while SPIN-BO (Response Transfer) leads in Recall@5. At 200 assays, \method{} (Both) achieves 85.8\% optimum success versus 73.3\% for Target-only BO, with Recall@5 and Recall@20 of 83.6\% and 84.5\%, compared with 76.9\% for both metrics under Target-only BO. DeltaBO-MS-TS achieves slightly higher optimum success (86.6\% versus 85.8\%), while SPIN-BO (Response Transfer) leads in Recall@5 and Recall@20. These results show that a single source profile can provide useful guidance, while the multi-source setting yields a higher optimum-success rate of 95.0\%.

\begin{table}[t]
\centering\small
\renewcommand{\arraystretch}{0.90}
\setlength{\tabcolsep}{3pt}
\caption{\textbf{Single-source discovery at 100 and 200 target assays.} Equal-panel means across the 270 directed source--target tasks. NB: normalized best; Opt: optimum success; R@5/R@20: Recall@5/Recall@20. Higher is better; bold marks the best displayed mean within each budget, including ties.}
\label{tab:bzip-single-source-200}
\fitTable{%
\begin{tabular}{@{}l*{8}{r}@{}}
\toprule
& \multicolumn{4}{c}{100 assays}
& \multicolumn{4}{c}{200 assays} \\
\cmidrule(lr){2-5}\cmidrule(l){6-9}
Method
& NB & Opt & R@5 & R@20
& NB & Opt & R@5 & R@20 \\
\midrule
SPIN-BO (Both)
& \textbf{0.978} & \textbf{0.692} & 0.672 & \textbf{0.665}
& 0.990 & 0.858 & 0.836 & 0.845 \\
SPIN-BO (Response Transfer)
& 0.975 & 0.679 & \textbf{0.676} & 0.660
& 0.988 & 0.845 & \textbf{0.839} & \textbf{0.858} \\
SPIN-BO (Representation Transfer)
& 0.968 & 0.564 & 0.566 & 0.543
& 0.987 & 0.730 & 0.740 & 0.754 \\
\addlinespace[1pt]
DeltaBO-MS-TS
& 0.973 & 0.683 & 0.672 & 0.654
& 0.987 & \textbf{0.866} & 0.835 & 0.847 \\
DynMeanBO-MS-TS
& 0.977 & 0.640 & 0.649 & 0.582
& 0.988 & 0.769 & 0.810 & 0.801 \\
RGPE-2022-MS-TS
& 0.959 & 0.573 & 0.574 & 0.542
& 0.980 & 0.731 & 0.777 & 0.782 \\
\addlinespace[1pt]
Target-only BO
& 0.959 & 0.536 & 0.557 & 0.488
& 0.983 & 0.733 & 0.769 & 0.769 \\
ALDE-style
& 0.920 & 0.360 & 0.352 & 0.316
& 0.962 & 0.610 & 0.584 & 0.567 \\
EVOLVEpro-style
& 0.963 & 0.558 & 0.543 & 0.500
& \textbf{0.993} & 0.844 & 0.782 & 0.766 \\
Random
& 0.892 & 0.170 & 0.181 & 0.178
& 0.939 & 0.366 & 0.368 & 0.355 \\
\bottomrule
\end{tabular}
}
\end{table}

\subsection{Biology-Agnostic Source Panels}
\label{app:bzip-random-panels}

To evaluate transfer without biologically curated source groups, we construct ten additional panels without using bZIP family membership, sequence similarity, or known interaction biology. For each panel, we first randomly select a mutant background and then retain ten partners chosen to maximize the number of variants jointly observed across the panel. The resulting mutant backgrounds are ATF4, BATF2, CEBPB, CREB3, CREM, DBP, FOSB, JUNB, MAFG, and XBP1, with candidate libraries containing 572--657 variants.

We evaluate two source-count settings using the same ten panels and 100 target problems. In the 9-source setting, each partner serves in turn as the target and the remaining nine partners are used as sources. In the 5-source setting, each partner again serves as the target, while five of the remaining nine partners are sampled without replacement once for each background--target pair and held fixed across campaign seeds.

Each campaign begins with 20 shared initial target assays and adds nine batches of 20, for a total budget of 200 assays. These experiments use five campaign seeds per target, compared with ten in the biologically grouped analysis. The ten methods and four discovery metrics are the same as in Section~\ref{sec:real-data}. Results are averaged over seeds within each target, targets within each panel, and then equally across the ten panels. Shaded intervals are descriptive 95\% percentile intervals from 2,500 bootstrap resamples of the ten mutant-background panels.

\begin{figure}[htbp]
\centering
\includegraphics[width=0.94\linewidth]{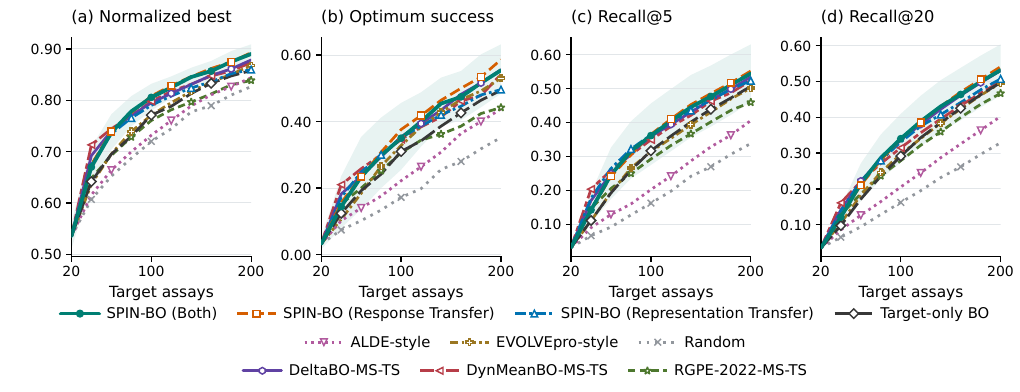}
\caption{\textbf{Nine-source discovery with biology-agnostic panels.}
Curves show equal-panel means for normalized best score, optimum success, Recall@5, and Recall@20 as the target-assay budget increases. Shading shows descriptive 95\% bootstrap intervals for \method{} (Both).}
\label{fig:bzip-random-9v1}
\end{figure}

\paragraph{Nine-source discovery.}
Figure~\ref{fig:bzip-random-9v1} shows the discovery trajectories, and Table~\ref{tab:bzip-random-9v1} summarizes results at both 100 and 200 target assays. At 100 assays, \method{} (Both) outperforms Target-only BO across all four metrics, including optimum success of 35.0\% versus 31.0\% and Recall@20 of 34.0\% versus 29.2\%. SPIN-BO (Response Transfer) achieves the highest normalized best score (0.808), optimum success (37.6\%), and Recall@5 (36.5\%), while tying \method{} (Both) in Recall@20. DeltaBO-MS-TS slightly exceeds \method{} (Both) in optimum success (35.4\% versus 35.0\%). At 200 assays, \method{} (Both) continues to outperform Target-only BO across all four metrics, while SPIN-BO (Response Transfer) achieves the highest mean across all four metrics. Its optimum-success rate reaches 58.6\%, compared with 55.4\% for \method{} (Both) and 55.6\% for DeltaBO-MS-TS. SPIN-BO (Representation Transfer) also outperforms Target-only BO across all four final-budget metrics, indicating that both transfer mechanisms remain useful even without biologically curated source panels.

\begin{table}[htbp]
\centering\small
\renewcommand{\arraystretch}{0.90}
\setlength{\tabcolsep}{3pt}
\caption{\textbf{Nine-source discovery with biology-agnostic panels at 100 and 200 target assays.} Equal-panel means across the ten panels. NB: normalized best; Opt: optimum success; R@5/R@20: Recall@5/Recall@20. Higher is better; bold marks the best displayed mean within each budget, including ties.}
\label{tab:bzip-random-9v1}
\fitTable{%
\begin{tabular}{@{}l*{8}{r}@{}}
\toprule
& \multicolumn{4}{c}{100 assays}
& \multicolumn{4}{c}{200 assays} \\
\cmidrule(lr){2-5}\cmidrule(l){6-9}
Method
& NB & Opt & R@5 & R@20
& NB & Opt & R@5 & R@20 \\
\midrule
SPIN-BO (Both)
& 0.805 & 0.350 & 0.361 & \textbf{0.340}
& 0.890 & 0.554 & 0.544 & 0.531 \\
SPIN-BO (Response Transfer)
& \textbf{0.808} & \textbf{0.376} & \textbf{0.365} & \textbf{0.340}
& \textbf{0.893} & \textbf{0.586} & \textbf{0.552} & \textbf{0.541} \\
SPIN-BO (Representation Transfer)
& 0.790 & 0.352 & 0.363 & 0.331
& 0.860 & 0.496 & 0.523 & 0.507 \\
\addlinespace[1pt]
DeltaBO-MS-TS
& 0.795 & 0.354 & 0.359 & 0.336
& 0.878 & 0.556 & 0.534 & 0.530 \\
DynMeanBO-MS-TS
& 0.798 & 0.346 & 0.349 & 0.314
& 0.874 & 0.542 & 0.524 & 0.500 \\
RGPE-2022-MS-TS
& 0.760 & 0.306 & 0.292 & 0.279
& 0.839 & 0.442 & 0.459 & 0.467 \\
\addlinespace[1pt]
Target-only BO
& 0.771 & 0.310 & 0.316 & 0.292
& 0.858 & 0.494 & 0.506 & 0.497 \\
ALDE-style
& 0.732 & 0.222 & 0.202 & 0.206
& 0.844 & 0.438 & 0.406 & 0.402 \\
EVOLVEpro-style
& 0.771 & 0.328 & 0.314 & 0.297
& 0.867 & 0.530 & 0.501 & 0.495 \\
Random
& 0.720 & 0.172 & 0.162 & 0.162
& 0.826 & 0.352 & 0.338 & 0.329 \\
\bottomrule
\end{tabular}
}
\end{table}

\begin{figure}[htbp]
\centering
\includegraphics[width=0.94\linewidth]{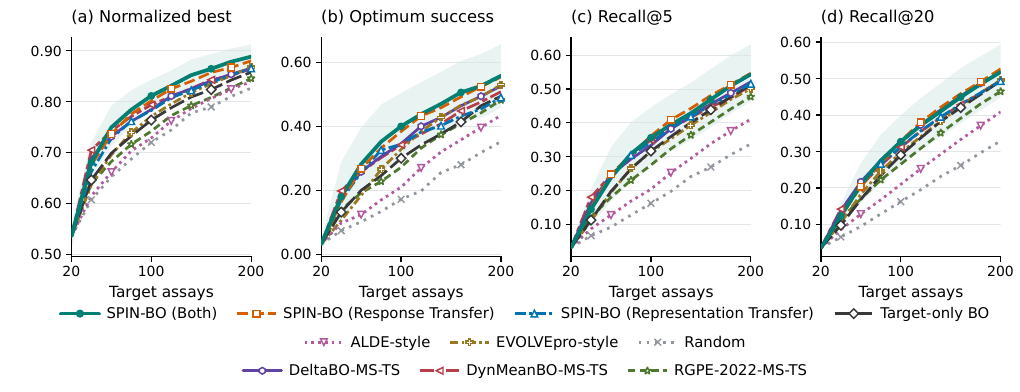}
\caption{\textbf{Five-source discovery with biology-agnostic panels.}
Curves show equal-panel means for normalized best score, optimum success, Recall@5, and Recall@20 as the target-assay budget increases. Shading shows descriptive 95\% bootstrap intervals for \method{} (Both).}
\label{fig:bzip-random-5v1}
\end{figure}

\paragraph{Five-source discovery.}
Figure~\ref{fig:bzip-random-5v1} shows the discovery trajectories, and Table~\ref{tab:bzip-random-5v1} summarizes results at both 100 and 200 target assays. At 100 assays, \method{} (Both) achieves the highest normalized best score (0.811) and optimum success (40.0\%), compared with 0.763 and 30.0\% for Target-only BO. Its optimum-success rate also exceeds DeltaBO-MS-TS (34.6\%), DynMeanBO-MS-TS (34.2\%), and RGPE-2022-MS-TS (27.2\%). SPIN-BO (Response Transfer) leads in Recall@5 and Recall@20, while DeltaBO-MS-TS slightly exceeds \method{} (Both) in Recall@20 (32.8\% versus 32.7\%). At 200 assays, \method{} (Both) continues to outperform Target-only BO across all four metrics, achieving the highest normalized best score and optimum-success rate, with the latter reaching 55.8\% versus 52.6\% for DeltaBO-MS-TS. SPIN-BO (Response Transfer) attains the highest Recall@5 and Recall@20, while SPIN-BO (Representation Transfer) improves normalized best score and Recall@5 over Target-only BO. Overall, these results demonstrate that useful cross-partner transfer remains possible even without biologically curated source panels.

\begin{table}[htbp]
\centering\small
\renewcommand{\arraystretch}{0.90}
\setlength{\tabcolsep}{3pt}
\caption{\textbf{Five-source discovery with biology-agnostic panels at 100 and 200 target assays.} Equal-panel means across the ten panels. NB: normalized best; Opt: optimum success; R@5/R@20: Recall@5/Recall@20. Higher is better; bold marks the best displayed mean within each budget, including ties.}
\label{tab:bzip-random-5v1}
\fitTable{%
\begin{tabular}{@{}l*{8}{r}@{}}
\toprule
& \multicolumn{4}{c}{100 assays}
& \multicolumn{4}{c}{200 assays} \\
\cmidrule(lr){2-5}\cmidrule(l){6-9}
Method
& NB & Opt & R@5 & R@20
& NB & Opt & R@5 & R@20 \\
\midrule
SPIN-BO (Both)
& \textbf{0.811} & \textbf{0.400} & 0.356 & 0.327
& \textbf{0.888} & \textbf{0.558} & 0.544 & 0.518 \\
SPIN-BO (Response Transfer)
& 0.801 & 0.384 & \textbf{0.361} & \textbf{0.329}
& 0.880 & 0.554 & \textbf{0.547} & \textbf{0.526} \\
SPIN-BO (Representation Transfer)
& 0.782 & 0.344 & 0.343 & 0.313
& 0.865 & 0.490 & 0.516 & 0.493 \\
\addlinespace[1pt]
DeltaBO-MS-TS
& 0.784 & 0.346 & 0.334 & 0.328
& 0.866 & 0.526 & 0.521 & 0.517 \\
DynMeanBO-MS-TS
& 0.794 & 0.342 & 0.350 & 0.312
& 0.864 & 0.508 & 0.511 & 0.495 \\
RGPE-2022-MS-TS
& 0.742 & 0.272 & 0.275 & 0.265
& 0.845 & 0.482 & 0.477 & 0.465 \\
\addlinespace[1pt]
Target-only BO
& 0.763 & 0.300 & 0.316 & 0.290
& 0.858 & 0.494 & 0.513 & 0.493 \\
ALDE-style
& 0.728 & 0.210 & 0.204 & 0.210
& 0.839 & 0.434 & 0.411 & 0.408 \\
EVOLVEpro-style
& 0.771 & 0.328 & 0.314 & 0.297
& 0.867 & 0.530 & 0.501 & 0.495 \\
Random
& 0.720 & 0.172 & 0.162 & 0.162
& 0.826 & 0.352 & 0.338 & 0.329 \\
\bottomrule
\end{tabular}
}
\end{table}

\subsection{Biological Similarity and Retrospective Transfer Diagnostics}
\label{app:bzip-biological-diagnostics}
\begingroup

\paragraph{Similarity and empirical landscape smoothness.}
We measure partner similarity using sequence identity from global alignments of the experimental constructs \citep{needleman1970general,gotoh1982improved} and cosine similarity between frozen ESM2 partner embeddings \citep{lin2023esm}. We also compute Pearson and Spearman correlations between source and target responses across the shared mutant library.

To characterize local landscape smoothness \citep{szendro2013landscapes}, we define a normalized roughness measure based on the $k$ nearest neighbors in raw ESM2 mutant-embedding space:
\begin{equation}
R_k(T)=
\frac{\frac{1}{Mk}\sum_{m=1}^{M}\sum_{j\in\mathcal N_k(m)}(Y_m^T-Y_j^T)^2}
{\frac{1}{M(M-1)}\sum_{m\ne j}(Y_m^T-Y_j^T)^2},
\label{eq:bzip-biological-roughness}
\end{equation}
where $\mathcal N_k(m)$ denotes the $k$ nearest mutants to mutant $m$. Smaller $R_k$ indicates a smoother landscape, with $k=10$ as the primary choice and $k=5,20$ for sensitivity analyses. Response correlations and target roughness are retrospective diagnostics requiring target measurements.

\paragraph{Comparison across source-panel settings.}
Table~\ref{tab:bzip-biological-diagnostics} compares biological similarity, response correlations, and landscape roughness across the three settings. Biologically grouped panels exhibit higher mean sequence identity (0.579 versus 0.341--0.345), stronger source--target response correlation (Pearson: 0.791 versus 0.076--0.077), and smoother target landscapes ($R_{10}=0.482$ versus 0.861) than biology-agnostic panels.

\begin{table}[htbp]
\centering\small
\caption{\textbf{Biological similarity and empirical landscape diagnostics.} Equal-panel means, with sources averaged within targets. Lower $R_k$ indicates smoother landscapes.}
\label{tab:bzip-biological-diagnostics}
\fitTable{%
\begin{tabular}{lrrr}
\toprule
Diagnostic & Grouped & Agnostic 9 & Agnostic 5 \\
\midrule
Sequence identity & 0.579 & 0.341 & 0.345 \\
ESM2 cosine similarity & 0.953 & 0.880 & 0.881 \\
Signed Pearson correlation & 0.791 & 0.076 & 0.077 \\
Signed Spearman correlation & 0.714 & 0.073 & 0.074 \\
Target roughness $R_{10}$ & 0.482 & 0.861 & 0.861 \\
Source roughness $R_{10}$ & 0.482 & 0.861 & 0.872 \\
Target roughness $R_{5}$ & 0.425 & 0.844 & 0.844 \\
Target roughness $R_{20}$ & 0.542 & 0.875 & 0.875 \\
Source roughness $R_{5}$ & 0.425 & 0.844 & 0.854 \\
Source roughness $R_{20}$ & 0.542 & 0.875 & 0.884 \\
\bottomrule
\end{tabular}
}
\end{table}

We further compare SPIN-BO (Both) with Target-only BO using matched discovery gains at 100 and 200 assays (Table~\ref{tab:bzip-biological-gains} and Figure~\ref{fig:bzip-biological-gain-comparison}). At 100 assays, biologically grouped panels show larger gains in Optimum Success (0.285 versus 0.040--0.100), Recall@5 (0.193 versus 0.040--0.045), and Recall@20 (0.235 versus 0.037--0.048), although not in Normalized Best. Similar patterns hold at 200 assays. These comparisons are descriptive because the benchmark settings differ in task composition and source selection.

\begin{table}[htbp]
\centering\small
\caption{\textbf{Paired SPIN-BO (Both) minus Target-only gains.} Equal-panel averages at 100 and 200 target assays; NB denotes normalized best, Opt optimum success, and R@5/R@20 recall.}
\label{tab:bzip-biological-gains}
\fitTable{%
\begin{tabular}{llrrrr}
\toprule
Benchmark & Assays & Normalized Best & Optimum Success & Recall@5 & Recall@20 \\
\midrule
Grouped & 100 & 0.032 & 0.285 & 0.193 & 0.235 \\
Grouped & 200 & 0.015 & 0.217 & 0.123 & 0.118 \\
Agnostic 9 & 100 & 0.035 & 0.040 & 0.045 & 0.048 \\
Agnostic 9 & 200 & 0.032 & 0.060 & 0.038 & 0.035 \\
Agnostic 5 & 100 & 0.048 & 0.100 & 0.040 & 0.037 \\
Agnostic 5 & 200 & 0.030 & 0.064 & 0.031 & 0.025 \\
\bottomrule
\end{tabular}
}
\end{table}

\begin{figure}[htbp]
\centering
\includegraphics[width=0.96\linewidth]{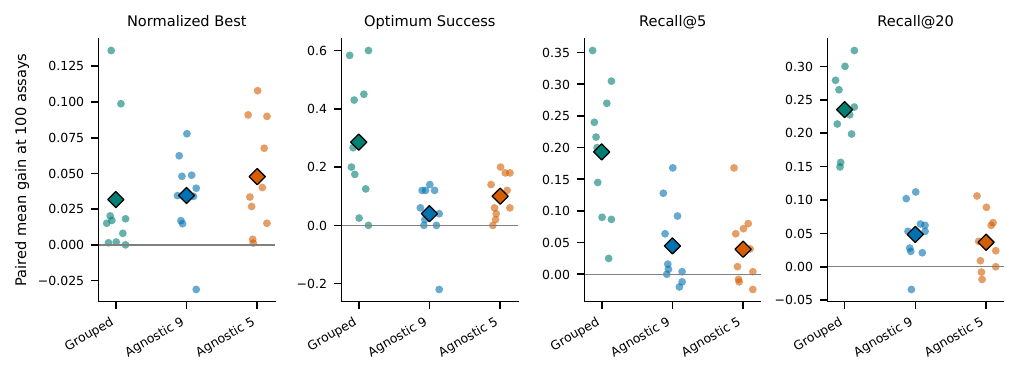}
\caption{\textbf{Paired discovery gains across source-panel settings at 100 assays.} Dots represent panels and diamonds equal-panel means; cross-setting differences are descriptive.}
\label{fig:bzip-biological-gain-comparison}
\end{figure}

\FloatBarrier
\endgroup

\begingroup

\section{Incomplete Source Interaction Landscapes}
\label{app:sparse-source}

\subsection{Source-Only Completion Before Bayesian Optimization}
\label{app:sparse-completion}

SPIN-BO requires candidate-aligned source-response covariates during target optimization, but these need not all be experimentally measured. Let $R_{sm}=1$ when the response $Y_{sm}^{\mathcal S}$ of source partner $s$ to mutant $B_m$ has been observed, and $R_{sm}=0$ otherwise. For each source $s$, we fit a separate regression function $\widehat g_s$ using only its available mutant--response pairs, $\{(e(B_m),Y_{sm}^{\mathcal S}):R_{sm}=1\}$, where $e(B_m)$ denotes a fixed sequence embedding. The source-response bank used for optimization is then
\[
\widetilde Y_{sm}^{\mathcal S} =
\begin{cases}
Y_{sm}^{\mathcal S}, & R_{sm}=1,\\
\widehat g_s(e(B_m)), & R_{sm}=0.
\end{cases}
\]
This preprocessing interface is model-agnostic: possible source-wise regressors include kernel ridge regression, neural predictors, and Gaussian-process (GP) regression. The construction accommodates different observed mutant subsets across source partners, provided candidate sequences are known and the regression models can predict at those candidates. No target assay or hidden source response is used to fit the imputers, and observed source responses are not replaced by fitted values.

The completed profiles enter the response-level mean $a_{\mathcal S}(B_m;\beta)$ in Section~\ref{sec:response_transfer}. In contrast, the protein-pair encoder used for representation-level transfer is trained only on genuinely observed source--mutant pairs, without treating imputed responses as labels. Both the completed profiles and the encoder are frozen before the target campaign; the subsequent calibration, residual GP, and batch acquisition remain unchanged. Target-stage predictive uncertainty is conditional on these preprocessed inputs.

\subsection{Missingness Designs and Evaluation Protocol}
\label{app:sparse-masks}

We evaluate incomplete source landscapes using the same 54 biologically grouped bZIP retrospective tasks as in Section~\ref{sec:real-data}, with the original source bank serving as the complete-source reference. For each source, we introduce missing rates of $30\%$, $50\%$, and $70\%$ under two mechanisms, generating three mask replicates per condition and using ten matched BO seeds per task. The candidate libraries and target-assay protocol remain unchanged, with unqueried target responses reserved for retrospective evaluation.

Under the response-independent (MAR) setting, each source retains $\lfloor(1-r)M\rfloor$ randomly selected mutant responses, where $r\in\{0.3,0.5,0.7\}$. The masks are nested across missing rates within each replicate. This mechanism is formally MCAR, a special case of MAR. The MNAR setting instead mimics biologically informed assay selection, where higher-response variants are more likely to be measured. For each source, responses are min--max normalized to $z_{sm}\in[0,1]$, with missingness probabilities defined by
\[
\Pr(R_{sm}=0\mid Y_{sm}^{\mathcal S})
=\operatorname{logit}^{-1}(\alpha_s-\gamma z_{sm}),
\qquad \gamma=\log 10.
\]
The source-specific intercept $\alpha_s$ is calibrated to achieve an average missing probability of $r$, while $\gamma=\log 10$ makes the odds of missingness ten times higher at $z=0$ than at $z=1$. Missingness indicators are sampled independently from Bernoulli distributions, without enforcing exact missing counts or nested masks across rates. Complete source responses are used only to generate MNAR masks and evaluate performance, not for imputation or BO.

For GP imputation, we fit a separate GP to each source's observed responses using frozen ESM2 mutant embeddings, with training-based input scaling and response standardization. An isotropic RBF kernel with hyperparameters estimated by marginal likelihood yields posterior-mean predictions for missing responses, transformed back to the original scale. As a simpler alternative, source-mean imputation replaces missing entries with the mean observed response within each source. Both methods preserve observed responses. The source-side GP imputer is distinct from SPIN-BO's Mat\'ern-$5/2$ target-specific residual GP.

We compare complete-source SPIN-BO as a reference, SPIN-BO with GP or source-mean imputation, and three transfer-BO baselines (DeltaBO, DynMeanBO, and RGPE) using GP-completed source profiles. Target-only BO, ALDE-style, and EVOLVEpro-style serve as source-independent comparators. All methods follow the same 200-assay protocol (20 initial assays and nine batches of 20), with transfer-BO adaptations detailed in Appendix~\ref{app:simulation}. Results are averaged over masks and campaign seeds, then aggregated equally across panels as in Appendix~\ref{app:bzip-panels}. We report the 200-assay results.

\begin{table}[!htbp]
\centering

\begingroup
\setlength{\tabcolsep}{1.6pt}
\renewcommand{\arraystretch}{1.05}
\scriptsize

\caption{\textbf{Sparse-source bZIP discovery under response-independent masking (MCAR).}
Equal-panel means at 200 target assays across 54 tasks. NB: normalized best; Opt: optimum success; R@5/R@20: Recall@5/Recall@20. Higher is better. Bold denotes the best mean among methods excluding the complete-source reference.}
\label{tab:sparse-mar-200}
\resizebox{\linewidth}{!}{%
\begin{tabular}{@{}l*{12}{r}@{}}
\toprule
Method & \multicolumn{4}{c}{30\% missing} & \multicolumn{4}{c}{50\% missing} & \multicolumn{4}{c}{70\% missing}\\
\cmidrule(lr){2-5}\cmidrule(lr){6-9}\cmidrule(l){10-13}
 & NB & Opt & R@5 & R@20 & NB & Opt & R@5 & R@20 & NB & Opt & R@5 & R@20\\
\midrule
Complete-source SPIN-BO & 0.998 & 0.950 & 0.891 & 0.887 & 0.998 & 0.950 & 0.891 & 0.887 & 0.998 & 0.950 & 0.891 & 0.887\\
\addlinespace[1.5pt]
SPIN-BO (GP) & \textbf{0.996} & \textbf{0.921} & \textbf{0.862} & \textbf{0.861} & \textbf{0.995} & \textbf{0.903} & \textbf{0.843} & 0.841 & 0.988 & 0.827 & 0.793 & 0.803\\
SPIN-BO (Source-mean) & \textbf{0.996} & 0.884 & 0.831 & 0.829 & 0.994 & 0.846 & 0.819 & 0.809 & 0.989 & 0.771 & 0.776 & 0.775\\
DeltaBO (GP) & 0.993 & 0.913 & 0.846 & \textbf{0.861} & 0.990 & 0.881 & 0.835 & \textbf{0.850} & 0.982 & 0.823 & \textbf{0.807} & \textbf{0.826}\\
DynMeanBO (GP) & 0.984 & 0.752 & 0.806 & 0.795 & 0.982 & 0.743 & 0.797 & 0.787 & 0.981 & 0.724 & 0.793 & 0.782\\
RGPE (GP) & 0.979 & 0.721 & 0.777 & 0.789 & 0.980 & 0.717 & 0.777 & 0.781 & 0.979 & 0.714 & 0.777 & 0.778\\
ALDE-style & 0.962 & 0.610 & 0.584 & 0.567 & 0.962 & 0.610 & 0.584 & 0.567 & 0.962 & 0.610 & 0.583 & 0.567\\
EVOLVEpro-style & 0.993 & 0.844 & 0.782 & 0.766 & 0.993 & 0.844 & 0.782 & 0.766 & \textbf{0.993} & \textbf{0.846} & 0.783 & 0.766\\
Target-only BO & 0.983 & 0.733 & 0.769 & 0.769 & 0.983 & 0.733 & 0.769 & 0.769 & 0.983 & 0.733 & 0.768 & 0.769\\
\bottomrule
\end{tabular}
}

\endgroup
\end{table}

\begin{table}[!htbp]
\centering
\begingroup
\setlength{\tabcolsep}{1.6pt}
\renewcommand{\arraystretch}{1.05}
\scriptsize

\caption{\textbf{Sparse-source bZIP discovery under response-dependent masking (MNAR).}
Equal-panel means at 200 target assays. More favorable source responses are more likely to be observed. Metrics, comparison group, and bolding follow Table~\ref{tab:sparse-mar-200}.}
\label{tab:sparse-mnar-200}
\resizebox{\linewidth}{!}{%
\begin{tabular}{@{}l*{12}{r}@{}}
\toprule
Method & \multicolumn{4}{c}{30\% missing} & \multicolumn{4}{c}{50\% missing} & \multicolumn{4}{c}{70\% missing}\\
\cmidrule(lr){2-5}\cmidrule(lr){6-9}\cmidrule(l){10-13}
 & NB & Opt & R@5 & R@20 & NB & Opt & R@5 & R@20 & NB & Opt & R@5 & R@20\\
\midrule
Complete-source SPIN-BO & 0.998 & 0.950 & 0.891 & 0.887 & 0.998 & 0.950 & 0.891 & 0.887 & 0.998 & 0.950 & 0.891 & 0.887\\
\addlinespace[1.5pt]
SPIN-BO (GP) & \textbf{0.997} & \textbf{0.927} & \textbf{0.872} & 0.865 & 0.994 & \textbf{0.849} & \textbf{0.848} & 0.849 & 0.993 & 0.825 & 0.811 & 0.821\\
SPIN-BO (Source-mean) & 0.996 & 0.893 & 0.847 & 0.843 & \textbf{0.995} & 0.802 & 0.819 & 0.819 & \textbf{0.994} & 0.802 & 0.797 & 0.798\\
DeltaBO (GP) & 0.993 & 0.893 & 0.856 & \textbf{0.869} & 0.991 & 0.830 & 0.842 & \textbf{0.853} & 0.987 & 0.792 & \textbf{0.814} & \textbf{0.830}\\
DynMeanBO (GP) & 0.985 & 0.764 & 0.817 & 0.800 & 0.984 & 0.747 & 0.805 & 0.797 & 0.983 & 0.744 & 0.790 & 0.788\\
RGPE (GP) & 0.980 & 0.723 & 0.787 & 0.795 & 0.980 & 0.727 & 0.786 & 0.791 & 0.978 & 0.722 & 0.785 & 0.783\\
ALDE-style & 0.962 & 0.610 & 0.584 & 0.567 & 0.962 & 0.610 & 0.584 & 0.567 & 0.962 & 0.610 & 0.584 & 0.567\\
EVOLVEpro-style & 0.993 & 0.844 & 0.782 & 0.766 & 0.993 & 0.844 & 0.782 & 0.766 & 0.993 & \textbf{0.844} & 0.782 & 0.766\\
Target-only BO & 0.983 & 0.733 & 0.769 & 0.769 & 0.983 & 0.733 & 0.769 & 0.769 & 0.983 & 0.734 & 0.769 & 0.769\\
\bottomrule
\end{tabular}
}
\endgroup
\end{table}

\subsection{Results Under Partial Source Coverage}
\label{app:sparse-results}

Tables~\ref{tab:sparse-mar-200} and~\ref{tab:sparse-mnar-200} show that source-only completion can preserve substantial discovery gains despite incomplete source measurements. With response-independent masks, the optimum-success rate of SPIN-BO (GP) at 200 target assays is $0.921$, $0.903$, and $0.827$ at $30\%$, $50\%$, and $70\%$ missingness, respectively, compared with approximately $0.950$ for complete-source SPIN-BO and $0.733$ for Target-only BO. Under the response-dependent MNAR mechanism, SPIN-BO (GP) achieves $0.927$, $0.849$, and $0.825$ optimum success at the same missingness levels. These results indicate that imputed source-response profiles can remain informative even when a substantial fraction of historical measurements is withheld, while increasingly severe missingness generally reduces the transfer benefit.

The quality of source completion also matters. SPIN-BO (GP) achieves higher optimum success than source-mean completion across all missing rates under both mechanisms; for example, 0.903 versus 0.846 at 50\% MAR missingness and 0.849 versus 0.802 at 50\% MNAR missingness. It also outperforms GP-completed DeltaBO, DynMeanBO, and RGPE in optimum success across all six settings. These advantages become less pronounced at higher missing rates, with DeltaBO (GP) achieving slightly higher recall on selected metrics at 70\% missingness. Since source-independent baselines do not use source responses, we reuse their original retrospective results as fixed references across missingness settings. Only at 70\% missingness does EVOLVEpro-style outperform SPIN-BO (GP) on selected metrics.

These experiments directly relax the requirement that all source--mutant responses be measured, without changing SPIN-BO's target-stage optimization algorithm. They remain controlled masking studies on an originally complete, shared mutant library; practical campaigns can exhibit other missingness patterns, limited source observations, or prediction challenges outside the observed sequence region. In such settings, useful transfer depends on whether source-only models can adequately predict missing candidate-level responses, and the historical acquisition cost of source measurements must be assessed separately from the target assay budget.
\endgroup

\clearpage

\section{Additional retrospective discovery across PPI systems}
\label{app:additional-ppi}
\begingroup

\subsection{Experimental datasets and task construction}
We further assessed cross-partner discovery on two experimental protein--protein interaction systems distinct from the human bZIP benchmark.

\textbf{IgG1 Fc--Fc$\gamma$R.}
We used the deep mutational scanning titration dataset of \citet{keith2025fcgamma}, which reports effective antibody Fc--receptor association affinities ($\log K_a$) for human IgG1 Fc substitutions across Fc$\gamma$R conditions. We retained 4,282 single-amino-acid substitutions with finite measured responses for all six receptor conditions: Fc$\gamma$R1, Fc$\gamma$R2a-131H, Fc$\gamma$R2a-131R, Fc$\gamma$R2b, Fc$\gamma$R3a-158F, and Fc$\gamma$R3a-158V. Two pairs represent receptor allotypes rather than distinct receptor genes. Larger $\log K_a$ indicates stronger effective binding.

\textbf{KRAS--effectors/DARPins.}
We used the KRAS interaction profiling dataset of \citet{weng2024kras}, which quantified mutation effects on binding to RAF1, PIK3CG, RALGDS, SOS1, and engineered binding proteins DARPin K27 and DARPin K55. The optimization response is the released BindingPCA fitness score, \emph{not} a model-inferred binding free energy. We retained 2,417 common measured single-amino-acid substitutions across all six partners and oriented the responses so that larger values are preferred.

\textbf{Retrospective tasks.}
For each system, one receptor condition or binding partner was treated as the target and the remaining five as sources, yielding six leave-one-target-out tasks per system. The full complete-case candidate library was fixed across all six tasks. During each campaign, the held-out target landscape was revealed only through queried assays and used in full only for retrospective scoring. All methods shared the same initial queried variants for a given target and seed.

\subsection{Optimization and evaluation protocol}
Both systems used five paired campaign seeds per target. For IgG1, we began with 80 target assays and added 16 adaptive batches of 30 variants, giving a final budget of 560 assays ($13.1\%$ of the candidate library). For KRAS, 50 initial assays were followed by 12 batches of 30, giving 410 assays ($17.0\%$ of the candidate library). At each batch, methods followed their established surrogate-fitting and acquisition procedures; the SPIN-BO variants used fantasy-conditioned batch Thompson sampling. The shared source-supervised representations were trained without held-out target labels. We compared the four matched GP variants, DeltaBO-MS-TS, DynMeanBO-MS-TS, RGPE-2022-MS-TS, ALDE-style, EVOLVEpro-style, and Random search. Results were averaged over the five seeds within each target and then equally across the six targets.

\FloatBarrier
\subsection{IgG1 Fc--Fc\texorpdfstring{$\gamma$}{γ}R discovery}
Figure~\ref{fig:igg1-discovery} shows the complete discovery trajectories, while Table~\ref{tab:igg1-320-560} summarizes performance at 320 and 560 target assays, respectively. At 320 assays, SPIN-BO (Both) achieved optimum success of 0.833 and Recall@20 of 0.880, substantially exceeding Target-only BO (0.000 and 0.107), DeltaBO-MS-TS (0.567 and 0.560), DynMeanBO-MS-TS (0.300 and 0.368), and RGPE-2022-MS-TS (0.433 and 0.442). At the final 560-assay budget, SPIN-BO (Both) maintained optimum success of 0.833 and improved Recall@20 to 0.902, compared with 0.200 and 0.250 for Target-only BO, 0.667 and 0.690 for DeltaBO-MS-TS, 0.300 and 0.465 for DynMeanBO-MS-TS, and 0.533 and 0.560 for RGPE-2022-MS-TS. SPIN-BO (Both) also outperformed all three transfer-BO baselines across all four reported metrics at both checkpoints.

\begin{figure}[!htbp]
  \centering
  \includegraphics[width=0.96\linewidth]{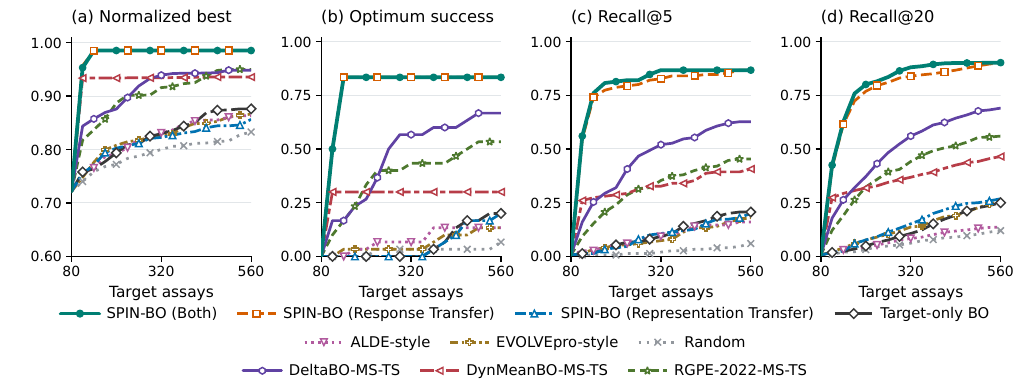}
  \caption{Retrospective discovery on IgG1 Fc--Fc$\gamma$R. Equal-target means across six receptor conditions and five paired seeds, using all 4,282 shared mutants. The starting budget is 80 assays, followed by 16 batches of 30 to 560 assays.}
  \label{fig:igg1-discovery}
\end{figure}

\begin{table}[H]
  \centering
  \small

  \caption{IgG1 Fc--Fc$\gamma$R retrospective discovery at 320 and 560 target assays. Equal-target means over six targets and five seeds. NB: normalized best; Opt: optimum success; R@5/R@20: Recall@5/Recall@20. Higher is better; bold indicates the largest unrounded mean within each budget, including exact ties.}
  \label{tab:igg1-320-560}
  \setlength{\tabcolsep}{3pt}
  \fitTable{%
\begin{tabular}{@{}l*{8}{r}@{}}
\toprule
& \multicolumn{4}{c}{320 assays}
& \multicolumn{4}{c}{560 assays} \\
\cmidrule(lr){2-5}\cmidrule(l){6-9}
Method
& NB & Opt & R@5 & R@20
& NB & Opt & R@5 & R@20 \\
\midrule
SPIN-BO (Both)
& \textbf{0.985} & \textbf{0.833} & \textbf{0.867} & \textbf{0.880}
& \textbf{0.985} & \textbf{0.833} & \textbf{0.867} & \textbf{0.902} \\
SPIN-BO (Response Transfer)
& \textbf{0.985} & \textbf{0.833} & 0.827 & 0.838
& \textbf{0.985} & \textbf{0.833} & \textbf{0.867} & \textbf{0.902} \\
SPIN-BO (Representation Transfer)
& 0.823 & 0.000 & 0.107 & 0.152
& 0.856 & 0.200 & 0.200 & 0.268 \\
\addlinespace[1pt]
DeltaBO-MS-TS
& 0.939 & 0.567 & 0.520 & 0.560
& 0.948 & 0.667 & 0.627 & 0.690 \\
DynMeanBO-MS-TS
& 0.934 & 0.300 & 0.327 & 0.368
& 0.935 & 0.300 & 0.407 & 0.465 \\
RGPE-2022-MS-TS
& 0.916 & 0.433 & 0.353 & 0.442
& 0.950 & 0.533 & 0.453 & 0.560 \\
\addlinespace[1pt]
Target-only BO
& 0.829 & 0.000 & 0.093 & 0.107
& 0.876 & 0.200 & 0.207 & 0.250 \\
ALDE-style
& 0.831 & 0.067 & 0.093 & 0.083
& 0.863 & 0.133 & 0.160 & 0.137 \\
EVOLVEpro-style
& 0.826 & 0.033 & 0.073 & 0.137
& 0.866 & 0.133 & 0.180 & 0.260 \\
Random
& 0.800 & 0.033 & 0.020 & 0.062
& 0.833 & 0.067 & 0.060 & 0.120 \\
\bottomrule
\end{tabular}
}
\end{table}

\FloatBarrier
\subsection{KRAS--effectors/DARPin discovery}
Figure~\ref{fig:kras-discovery} and Table~\ref{tab:kras-200-410} present discovery results across the six KRAS binding partners. At 200 target assays, SPIN-BO (Both) achieves Recall@5 of 0.687 and Recall@20 of 0.590, outperforming all three transfer-BO baselines, whose highest corresponding values are 0.667 and 0.540. This advantage persists at 410 assays, where SPIN-BO (Both) reaches Recall@5 of 0.820 and Recall@20 of 0.733, compared with the best transfer-BO baseline values of 0.780 and 0.693, respectively. However, the advantages are not uniform across all metrics: DeltaBO-MS-TS attains slightly higher optimum success at 200 assays (0.700 versus 0.667), while SPIN-BO (Response Transfer) achieves the highest optimum success (0.833) and RGPE-2022-MS-TS marginally leads in normalized best score at 410 assays. Overall, these results demonstrate that SPIN-BO maintains a strong competitive advantage on the KRAS benchmark, consistently outperforming all three transfer-BO baselines in recovering top-ranked variants while remaining competitive across other discovery metrics.

\begin{figure}[!htbp]
  \centering
  \includegraphics[width=0.96\linewidth]{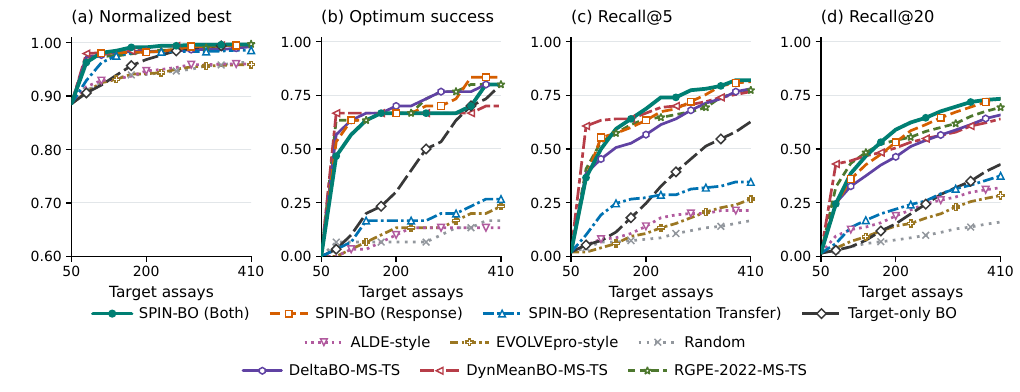}
  \caption{Retrospective discovery on KRAS--effectors/DARPins. Equal-target means across six partner tasks and five paired seeds over 2,417 shared mutants. The starting budget is 50 assays, followed by 12 batches of 30 to 410 assays.}
  \label{fig:kras-discovery}
\end{figure}

\begin{table}[H]
  \centering
  \small

  \caption{KRAS--effectors/DARPin retrospective discovery at 200 and 410 target assays. Equal-target means over six targets and five seeds. NB: normalized best; Opt: optimum success; R@5/R@20: Recall@5/Recall@20. Higher is better; bold indicates the largest unrounded mean within each budget.}
  \label{tab:kras-200-410}
  \setlength{\tabcolsep}{3pt}
  \fitTable{%
\begin{tabular}{@{}l*{8}{r}@{}}
\toprule
& \multicolumn{4}{c}{200 assays}
& \multicolumn{4}{c}{410 assays} \\
\cmidrule(lr){2-5}\cmidrule(l){6-9}
Method
& NB & Opt & R@5 & R@20
& NB & Opt & R@5 & R@20 \\
\midrule
SPIN-BO (Both)
& \textbf{0.991} & 0.667 & \textbf{0.687} & \textbf{0.590}
& 0.997 & 0.800 & \textbf{0.820} & 0.733 \\
SPIN-BO (Response Transfer)
& 0.982 & 0.667 & 0.633 & 0.532
& 0.997 & \textbf{0.833} & 0.813 & \textbf{0.735} \\
SPIN-BO (Representation Transfer)
& 0.983 & 0.167 & 0.273 & 0.220
& 0.986 & 0.267 & 0.347 & 0.375 \\
\addlinespace[1pt]
DeltaBO-MS-TS
& 0.984 & \textbf{0.700} & 0.567 & 0.463
& 0.992 & 0.800 & 0.780 & 0.658 \\
DynMeanBO-MS-TS
& 0.991 & 0.667 & 0.667 & 0.505
& 0.995 & 0.700 & 0.767 & 0.640 \\
RGPE-2022-MS-TS
& 0.982 & 0.667 & 0.640 & 0.540
& \textbf{0.997} & 0.800 & 0.773 & 0.693 \\
\addlinespace[1pt]
Target-only BO
& 0.968 & 0.300 & 0.247 & 0.152
& 0.996 & 0.800 & 0.627 & 0.428 \\
ALDE-style
& 0.947 & 0.100 & 0.140 & 0.188
& 0.960 & 0.133 & 0.213 & 0.320 \\
EVOLVEpro-style
& 0.942 & 0.133 & 0.107 & 0.142
& 0.959 & 0.233 & 0.267 & 0.283 \\
Random
& 0.940 & 0.067 & 0.080 & 0.077
& 0.963 & 0.167 & 0.167 & 0.160 \\
\bottomrule
\end{tabular}
}
\end{table}

\endgroup

\end{document}